\documentclass{article}
\usepackage{voxnexus}
\usepackage[T1]{fontenc}
\usepackage{microtype,amsmath,amssymb,booktabs,array,longtable,placeins,needspace}
\usepackage[numbers,square,sort&compress]{natbib}
\usepackage{xurl,fancyvrb}
\usepackage{hyperref}
\renewcommand{\ReportTitle}{VoxNexus-MT-0.6B: Compact Multilingual Translation from Structural Compression to Ultra-Low Bits}
\renewcommand{\ReportShort}{VoxNexus-MT-0.6B}
\renewcommand{\ReportTeam}{Zihao Wang, Zebiao Zhou, Xuemin Zhao, Dong Yu}
\renewcommand{\ReportByline}{Zihao Wang\textsuperscript{1}, Zebiao Zhou\textsuperscript{1}, Xuemin Zhao\textsuperscript{1}, Dong Yu\textsuperscript{2}}
\renewcommand{\ReportAffiliations}{\textsuperscript{1}VoxNexus, Singapore\\\textsuperscript{2}Independent Researcher, USA}
\renewcommand{\ReportContact}{\texttt{\{zihao.wang, zebiao.zhou, xuemin.zhao\}@voxnexus.ai, dongyu@ieee.org}}
\renewcommand{\ReportStatus}{Technical report}
\renewcommand{\ReportSubject}{Compact multilingual translation and quantization-aware training}
\renewcommand{\ReportKeywords}{machine translation, multilingual models, quantization-aware training, on-device inference}
\renewcommand{\ReportFrontNotes}{\begin{tabular}[b]{@{}l@{\quad}l@{}}
\textbf{Model weights} & \url{https://huggingface.co/voxnexusai/VoxNexus-MT-0.6B}\\
\textbf{Inference engine} & \url{https://github.com/VoxNexusAI/voxnexus-mt.cpp}\\
\textbf{On-device SDK} & \url{https://voxnexus.ai}
\end{tabular}}
\makeatletter
\newcommand{\ReportTableCaption}[2]{\@makecaption{#1}{#2}}
\makeatother
\begin{document}
\ReportFront
\begin{abstract}
We present VoxNexus-MT-0.6B, a 631M-parameter encoder-decoder model for direct translation across 33 languages and script variants. The model combines structural compression, direction-aware multilingual supervision, and complementary supervised and reward-based refinement. On matched language subsets of FLORES and WMT24++, the BF16 model ranks first among the evaluated translation models in the 2B class and below on all four neural metrics averaged over directions. With approximately 35\% of the parameters of Hy-MT3-1.8B, it achieves higher mean COMETKiwi-XXL scores on both FLORES (75.24 vs.~73.77 across 992 directions) and WMT24++ (79.16 vs.~76.18 across 27 directions). Through quantization-aware training, we reduce storage by 71\% to 346~MiB with Q4\_0 while keeping mean scores within 0.4 points of BF16 on both benchmarks. We further develop SPT1 (Sparse-Pair Ternary 1-bit), a mixed-precision format with 1.016-bit MLP weights that reduces the model footprint to 160~MiB. Both variants outperform Hy-MT3-1.8B in BF16 across all four neural metrics. We benchmark single-threaded CPU inference against competing models on four mainstream and two entry-level Android smartphones. On mainstream devices, decoding speeds average 99.10~tokens/s for Q4\_0 and 118.50~tokens/s for SPT1. On an entry-level smartphone with 2~GB of RAM running 32-bit Android, both variants exceed 10~tokens/s, while SPT1's proportional set size (PSS) peaks at just 197.6~MiB with a 50k output shortlist. These results demonstrate the practicality of high-quality multilingual translation on resource-constrained devices.

\end{abstract}
\begin{figure}[!htbp]\centering
\includegraphics[width=.92\linewidth]{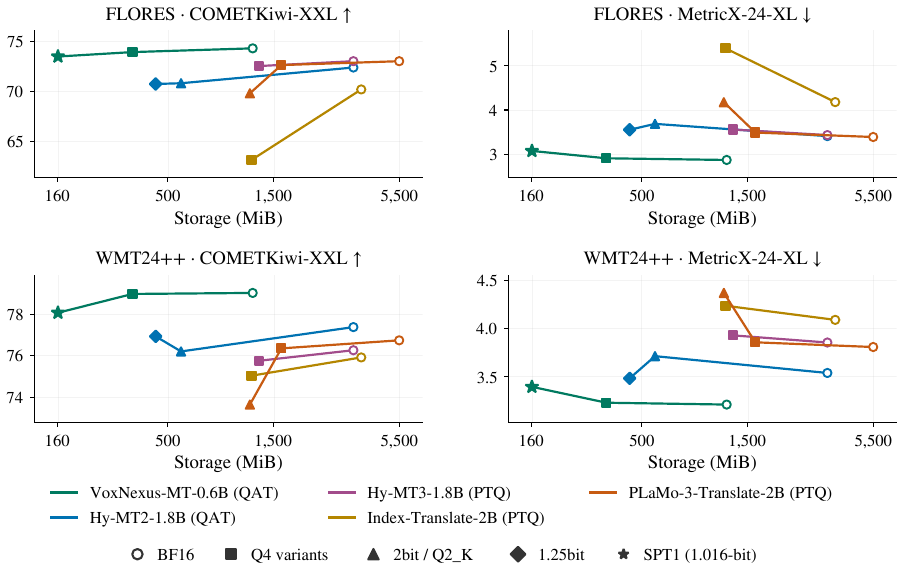}
\caption{Quality and storage on the 28 languages shared with PLaMo-3-Translate-2B (C28-P, Appendix A). All models are scored on 756 FLORES and 23 WMT24++ directions. The abstract compares models on 32 languages (C32).}\end{figure}
\FloatBarrier\Needspace{5\baselineskip}\section{Introduction}
A specialized translation model offers a different design point from a general-purpose large language model: it can devote a compact parameter budget to preserving meaning across languages without also supporting open-ended dialogue and broad instruction following. For many-to-many translation, however, a small model must do more than translate into and out of English. It must maintain useful representations and generation behavior across a much larger set of directed language pairs. Shared multilingual models support cross-language transfer, but broad language coverage does not itself ensure balanced directed translation quality \citep{ref13,ref2}. With 33 supported languages and script variants, our setting comprises 1,056 translation directions.

This report describes the development of VoxNexus-MT-0.6B. The model has 630,869,760 parameters and directly translates between supported languages using an encoder--decoder architecture. Its initialization inherits multilingual knowledge from T5Gemma 2 and a translation-specialized parent. We reduce vocabulary size and depth, recover the compressed model with supervised training, and refine its behavior with direction-aware data construction and post-training.

Three observations organize our approach. First, structural compression changes the model sufficiently that substantial recovery training remains useful even when the retained weights already belong to a capable translation system. Second, the presence of a language in a training corpus does not ensure adequate exposure for every direction involving that language. Source-side recognition, target-side generation, and their conditional relationship must all receive useful supervision. Third, improvements from different post-training objectives need not coincide: a reward-optimized model can be stronger overall while a separate supervised continuation is stronger on a targeted language group.

We address these observations with a staged recipe. Broad recovery is followed by refinement using direct parallel data, Pivot-aligned non-English examples, and Chinese enhancement. A reward-optimization branch improves general translation quality. A separate high-quality supervised continuation produces a weight delta that we transfer to the reward-optimized model. The resulting model remains a single 631M network at inference time.

We release BF16 and Q4\_0 as open-weight models under the VoxNexus MT Community License. The 346~MiB Q4\_0 GGUF runs in our open-source engine, voxnexus-mt.cpp. On the shared 32-language set, Q4\_0 outperforms the BF16 versions of Hy-MT2-1.8B, Hy-MT3-1.8B and Index-Translate-2B on all four neural metrics on both benchmarks.

Our on-device SDK provides SPT1 (Sparse-Pair Ternary 1-bit), a mixed-precision format with 1.016-bit MLP weights that fits the same 631M model into 160~MiB.

We compare quality against 13 baselines. Across four phones, single-thread throughput averages 99.10 tokens/s for Q4\_0 and 166.90 tokens/s for SPT1 with a target-language shortlist. On the 32-bit TECNO POP 7, Q4\_0 reaches 10.97 tokens/s and shortlisted SPT1 uses 197.6~MiB of peak PSS.

Our main contributions are:

\begin{itemize}
\item A 631M encoder--decoder model for direct translation across 33 languages and script variants, developed through structural compression and multilingual recovery.
\item A direction-aware training recipe combining multilingual supervision and complementary supervised and reward-based refinement, achieving leading average neural metric scores among the evaluated translation models in the 2B class and below.
\item Two variants developed through quantization-aware training (QAT) and precision-specific GRPO. Q4\_0 leads the quantized baselines on all four neural metrics. SPT1 uses 54\% less storage and still outperforms larger non-quantized baselines on these metrics.
\item A single-thread comparison with competing models on six Android devices, from flagship smartphones to an entry-level phone with 2~GB of RAM and a 32-bit operating system.
\end{itemize}

\FloatBarrier\Needspace{5\baselineskip}\section{Model Design}
\FloatBarrier\Needspace{5\baselineskip}\subsection{Initialization and compression lineage}
Text-to-text and multilingual denoising pretraining provide foundations for encoder--decoder adaptation \citep{ref11,ref12}. The approximately 1B translation parent was obtained by pruning and adapting the official T5Gemma2-1b-1b pretrained weights \citep{ref1}. Its main broad-recovery and high-quality refinement stages consumed an estimated 200B source-plus-target tokens, including approximately 100B supervised target tokens. These rounded estimates exclude official pretraining and earlier inherited adaptation. Table 1 summarizes the subsequent compression lineage.

\begin{table}[!htbp]
\centering
\ReportTableCaption{Table 1}{Model lineage.}
\small\setlength{\tabcolsep}{4pt}\renewcommand{\arraystretch}{1.15}
\begin{tabular}{@{}lrrrr@{}}\toprule
\textbf{Model} & \textbf{Encoder layers} & \textbf{Decoder layers} & \textbf{Vocabulary} & \textbf{Parameters} \\ \midrule
Official pretrained text backbone & 26 & 26 & 262,144 & 1,697,783,168 \\
Translation-specialized parent & 22 & 9 & 150,000 & 1,004,908,928 \\
Recovered intermediate & 16 & 8 & 128,219 & 791,922,432 \\
VoxNexus-MT-0.6B architecture & 12 & 6 & 128,219 & 630,869,760 \\
\bottomrule\end{tabular}
\par\VNTableNote{Counts refer to independent text-model parameters, with shared weights counted once.}
\end{table}

The official checkpoint also contains vision components, bringing its full parameter count to 2,115,977,456. We exclude those components from the text-backbone comparison so that their removal is not attributed to vocabulary or layer pruning.

Vocabulary reduction is accompanied by tokenizer evaluation. Reducing 262,144 entries to 150,000 increases token count by 1.066\% on average across a 102-language tokenizer holdout, with a maximum of 8.917\%. The subsequent reduction to 128,219 entries increases token count by 0.311\% on average across the selected 33-language holdout, with a maximum of 2.200\%. The final reduction from 16 encoder and 8 decoder layers to 12 and 6 leaves the vocabulary unchanged.

\FloatBarrier\Needspace{5\baselineskip}\subsection{Layer selection and retained structure}
Structural pruning followed by recovery training has also been studied for large language models \citep{ref14,ref15}. Earlier experiments showed that the layer subset with the lowest initial cross-entropy or perplexity did not necessarily yield the best translation quality after matched recovery training. We therefore retain all full-attention layers and select additional layers distributed across depth.

Tracing these selections through the translation parent gives the following ancestry in the official T5Gemma2-1b-1b 26-encoder/26-decoder text backbone. All indices are zero-based, listed in the order retained by each model.

\begin{table}[!htbp]\centering
\fontsize{10}{12}\selectfont\setlength{\tabcolsep}{7pt}\begin{tabular}{@{}lll@{}}\toprule
\textbf{Model depth} & \textbf{Stack} & \textbf{Original layer indices} \\ \midrule
\smash{\raisebox{-12pt}{\shortstack[l]{Translation parent\\22E--9D}}} & Encoder & 0,1,3,4,5,6,7,9,10,11,12,13,14,15,17,18,19,20,21,22,23,25 \\
 & Decoder & 1,3,5,11,15,17,21,23,25 \\
\addlinespace[4pt]
\smash{\raisebox{-12pt}{\shortstack[l]{Recovery intermediate\\16E--8D}}} & Encoder & 0,1,3,4,5,6,7,9,10,11,12,13,17,20,23,25 \\
 & Decoder & 1,3,5,11,15,17,23,25 \\
\addlinespace[4pt]
\smash{\raisebox{-12pt}{\shortstack[l]{VoxNexus-MT-0.6B\\12E--6D}}} & Encoder & 0,1,3,5,6,9,11,12,17,20,23,25 \\
 & Decoder & 1,5,11,17,23,25 \\
\bottomrule\end{tabular}\end{table}

Original decoder layer 0 was removed in an earlier pruning stage. The final full-attention blocks correspond to original layers 5, 11, 17, and 23 in both stacks.

The retained layers preserve their attention types and positional configuration. Shared embeddings and merged decoder self/cross-attention are inherited from T5Gemma 2 \citep{ref1}. We do not regenerate the sliding/full-attention pattern from the new layer indices. Hidden size, feed-forward width, and attention heads remain unchanged. This preserves the internal dimensions of surviving blocks and makes initialization a direct transfer of retained tensors.

The 12:6 encoder--decoder depth allocation preserves source-processing capacity while reducing autoregressive depth.

\FloatBarrier\Needspace{5\baselineskip}\subsection{Final architecture and input format}
The model has hidden size 1,152, feed-forward size 6,912, four query heads, one key/value head, and attention head dimension 256. The encoder is bidirectional. The autoregressive decoder uses the inherited merged self/cross-attention mechanism. Sliding attention uses a window of 512; full-attention layers are retained alongside it.

Encoder embeddings, decoder input embeddings, and the output projection share one matrix with 147,708,288 parameters. The model contains 630,869,760 independent parameters. Pure BF16 parameter payload is approximately 1.262 GB; this excludes runtime allocations such as activations and caches.

The encoder receives \texttt{BOS, source-language tag, target-language tag, source text, EOS}, and the decoder starts from \texttt{BOS}. Placing both language tags on the encoder allows the deeper encoder to learn target-conditioned semantic representations before decoding, rather than introducing the target language only at the decoder.

For example, English-to-Simplified-Chinese translation uses both language tags before the source sentence:

\begin{quote}\small
\begin{tabular}{@{}ll@{}}
Source & \texttt{Hello, world!}\\[3pt]
Encoder input & \texttt{BOS <src=eng\_Latn> <tgt=zho\_Hans>}\\
 & \texttt{Hello, world! EOS}\\[3pt]
Decoder start & \texttt{BOS}\\[3pt]
Target output & \raisebox{-0.15em}{\includegraphics[height=1em]{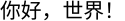}}\ \texttt{EOS}
\end{tabular}
\end{quote}
\FloatBarrier\Needspace{5\baselineskip}\section{Data and Training}
The training recipe separates three goals: restore translation after structural compression, supply useful supervision across directed language pairs, and combine general reward-based improvement with targeted Chinese enhancement. Figure 2 illustrates the training components and the update-composition experiment analyzed in Section 5.1. Stage-2 recipe variants share a Stage-1 initialization but produce distinct checkpoints.

\begin{figure}[!htbp]\centering
\includegraphics[width=.75\linewidth]{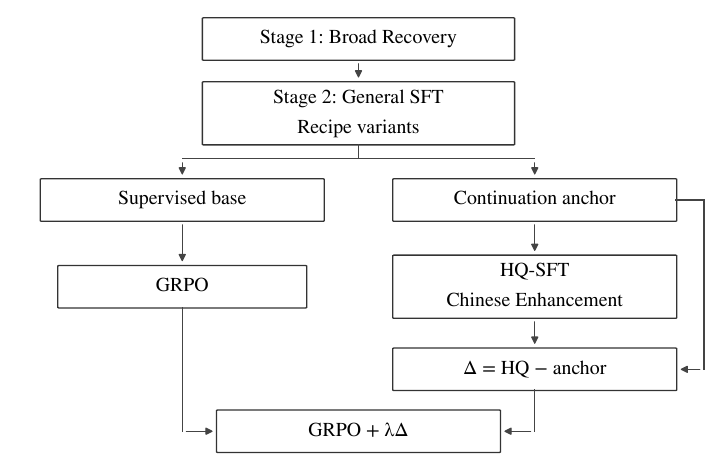}
\caption{Training components and update composition studied in Section 5.1. GRPO and HQ-SFT start from distinct Stage-2 recipe variants sharing a Stage-1 initialization. HQ-SFT enhances Simplified Chinese with multilingual replay.}\end{figure}

\FloatBarrier\Needspace{5\baselineskip}\subsection{Data accounting and construction}
Training data volume and training exposure are reported separately. A pair exposure counts an example each time it is consumed, including resampling. For the encoder--decoder model, total processed tokens comprise source tokens plus supervised target tokens; target-token counts include EOS but exclude decoder-start and padding. Tables 2--3 explicitly report target tokens.

The refinement mixture combines four sources:

\begin{enumerate}
\item \textbf{Main parallel data:} multilingual parallel examples inherited from the translation pipeline, including both English-centric and non-English directions.
\item \textbf{Pivot:} direct non-English pairs formed by joining translations with a shared normalized English source.
\item \textbf{Chinese Enhancement:} synthetic parallel examples covering Chinese translation in both directions, followed by revision and quality-based selection.
\item \textbf{AI-domain parallel data:} 2M Chinese--English examples incorporated into the English-related portion of the mixture.
\end{enumerate}
Pivot pairs are constructed from quality-filtered parallel data sharing an English source. Ambiguous joins and duplicates are removed, and the construction includes benchmark/dev exclusion checks. Filtering is applied to the English-aligned pairs before joining; it does not directly assess the quality of the newly formed non-English pair. The resulting Pivot source covers 812 directed language pairs. Pivoting connects translation tasks through a shared intermediate language \citep{ref23}. Here the pivot constructs training pairs; inference directly translates between the requested languages.

Chinese Enhancement supplies direct supervision for directions where the existing mixture is weaker. These examples are generated translations, not human-produced references. This use of generated sequences as supervision follows the general sequence-level distillation principle \citep{ref16}. The later high-quality continuation uses scores on this source to allocate a restricted continuation budget.

\begin{table}[!htbp]
\centering
\ReportTableCaption{Table 2}{Data-source accounting for the General SFT recipe used for GRPO.}
\small\setlength{\tabcolsep}{4pt}\renewcommand{\arraystretch}{1.15}
\begin{tabular}{@{}lrrr@{}}\toprule
\textbf{Source} & \textbf{Runtime pair exposures} & \textbf{Estimated target tokens} & \textbf{Directions} \\ \midrule
Main parallel data & 363.4M & 11.672B & 244 \\
Pivot & 83.5M & 3.825B & 812 \\
Chinese Enhancement & 36.3M & 1.790B & 64 \\
AI-domain data & 2M & 0.098B & 2 \\
Total & 485.2M & 17.38B & 1,056 distinct \\
\bottomrule\end{tabular}
\end{table}

Source-level token counts are estimates; the logged total is 17.38B target tokens.

\FloatBarrier\Needspace{5\baselineskip}\subsection{Direction-aware allocation}
The allocation problem is directed coverage: a language can be frequent overall but poorly represented in a particular translation direction. In addition, the same pair count can correspond to different target-token exposure depending on sentence length, tokenization, and preprocessing. We therefore move from language-level temperature sampling toward explicit direction quotas expressed in target-token units.

Figure 3 summarizes the allocation. The General SFT recipe used for GRPO assigns approximately 35\% of its target-token budget to English-related data, 33\% to original non-English parallel data, 22\% to Pivot, and 10\% to non-English Chinese Enhancement. These are mutually exclusive allocation groups; they differ from the source groups in Table 2, because a source can include both English and non-English examples.

\begin{figure}[!htbp]\centering
\includegraphics[width=.70\linewidth]{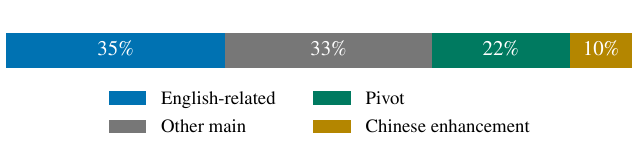}
\caption{Target-token allocation of General SFT. Groups are mutually exclusive; Chinese Enhancement denotes its non-English portion. Data-source totals and the separate HQ allocation appear in Table 2 and Section 3.4.}\end{figure}

Within Stage 2: General SFT, we also train a recipe variant with greater non-English and Chinese-directed exposure while preserving English exposure. This variant supplies the continuation anchor for HQ-SFT. In such an expansion, a smaller English percentage does not imply fewer English tokens. This distinction is important when interpreting English quality after changing the mixture.

\FloatBarrier\Needspace{5\baselineskip}\subsection{Stage 1: Broad Recovery and Stage 2: General SFT}
The 631M model is initialized from the recovered 792M intermediate. \textbf{Stage 1: Broad Recovery} uses token-level cross-entropy over a 33-language manifest with 192 directions. The available manifest contains approximately 1.523B runtime rows. The Stage-1 checkpoint is obtained after 270K updates, corresponding to 891.9M observed pair exposures and approximately 21.15B supervised target tokens. The token total is estimated from rounded training-log statistics.

Recovery uses AdamW, BF16 computation, eight-way data parallelism, ZeRO-2 optimizer sharding, and packed sequences of maximum length 512 \citep{ref24,ref25}. The learning rate warms up for 1K updates to 2\ensuremath{\times}\ensuremath{10^{-4}}, then follows an inverse-square-root schedule with a floor of 2\ensuremath{\times}\ensuremath{10^{-5}}.

\textbf{Stage 2: General SFT} refines the recovered model using multilingual parallel, Pivot, and Chinese Enhancement data. We use two data-mixture variants within this stage. One supplies the supervised base for GRPO; the other supplies the continuation anchor for HQ-SFT. Both start from the same Stage-1 checkpoint and use maximum sequence length 1,024, a learning rate of \ensuremath{10^{-5}} after 500 warmup updates, and a finite pass over their manifests. Their different data mixtures produce distinct supervised checkpoints. Table 3 summarizes the training stages and checkpoint roles.

\begin{table}[!htbp]
\centering
\ReportTableCaption{Table 3}{Supervised training stages and the roles of their checkpoints.}
\small\setlength{\tabcolsep}{4pt}\renewcommand{\arraystretch}{1.15}
\begin{tabular}{@{}lrrrr@{}}\toprule
\textbf{Stage / recipe role} & \textbf{Updates} & \textbf{Pair exposures} & \textbf{Target tokens} & \textbf{Peak/constant LR} \\ \midrule
Stage 1: Broad Recovery & 270K & 891.9M & \ensuremath{\approx}21.15B & 2\ensuremath{\times}\ensuremath{10^{-4}} peak \\
Stage 2: General SFT --- GRPO base & 207.8K & 485.2M & 17.38B & 1\ensuremath{\times}\ensuremath{10^{-5}} \\
Stage 2: General SFT --- HQ anchor & 244.2K & 564.5M & \ensuremath{\approx}20.52B & 1\ensuremath{\times}\ensuremath{10^{-5}} \\
HQ-SFT \textperiodcentered{} Chinese Enhancement & 6.0K additional & 18.5M & 500M & 3\ensuremath{\times}\ensuremath{10^{-6}} \\
\bottomrule\end{tabular}
\par\VNTableNote{The two Stage-2 rows are recipe variants, not consecutive training stages.}
\end{table}

\FloatBarrier\Needspace{5\baselineskip}\subsection{HQ-SFT: Chinese Enhancement}
The supervised model remains weaker on Simplified Chinese translation. We apply high-quality supervised fine-tuning (HQ-SFT) to both translation directions involving Simplified Chinese, with multilingual replay to retain broader coverage. This stage consumes 18.5M pair exposures and 500M supervised target tokens.

Chinese Enhancement data is filtered for translation quality, with direction-specific criteria to balance quality and coverage. Within comparable quality and length groups, selection prioritizes source rows not used by the continuation anchor.

The target-token allocation is 40\% Simplified Chinese to other languages, 20\% the reverse, and 1\% Simplified--Traditional conversion. Replay accounts for the remaining 39\%: 15\% English-related examples, 20\% Pivot, and 4\% other main data. This quality-based selection applies to the Chinese Enhancement portion, not automatically to all replay examples.

We inherit model weights and Adam state, restart the schedule and data cursor, warm up for 100 updates, and continue at 3\ensuremath{\times}\ensuremath{10^{-6}}. Training ends after 6,042 additional updates.

\FloatBarrier\Needspace{5\baselineskip}\subsection{GRPO with a DAPO-Style Token-Level Loss}
GRPO constructs relative training signals from groups of sampled outputs \citep{ref3}. A separate branch applies GRPO-style optimization to its Stage-2 supervised base with \textbf{DAPO-style token-level normalization}: masked token losses are summed and divided by the number of valid completion tokens across the entire distributed batch, rather than averaging separately normalized sequence losses \citep{ref32}.

Each update processes 64 source tasks and samples four candidate translations per task. Candidate generation uses temperature 0.8, top-p 0.95, and a maximum completion length of 512. Candidate translations receive reference-based quality scores as rewards for GRPO.

Let \ensuremath{r_i} denote the reward for candidate i and \ensuremath{\bar r} the mean reward for its four-candidate group. If every reward is finite and the group range is at least 0.02, we use

\begin{equation}\label{eq:group-advantage}
A_i = \operatorname{clip}\left(\frac{r_i-\bar r}{0.02},-3,3\right).
\end{equation}
Otherwise, the group's policy advantages are zero. This fixed scaling differs from division by the group's empirical reward standard deviation. The implementation uses one on-policy update, a DAPO-style token-normalized policy objective, and reference-policy KL regularization with coefficient 0.02. We retain symmetric ratio clipping and the fixed-scale advantages above; the DAPO designation refers to loss reduction rather than adoption of every component of the original algorithm. Learning rate is 5\ensuremath{\times}\ensuremath{10^{-7}}. The full training objective is given in Equation~\eqref{eq:training-objective} of Appendix B.

The GRPO checkpoint used in the composition study undergoes 3,500 updates, corresponding to 224K source-task exposures with four sampled translations per task.

\FloatBarrier\Needspace{5\baselineskip}\subsection{Supervised Update Transfer}
Task arithmetic represents a fine-tuning update as a weight difference that can be applied to another model \citep{ref5}. Averaging complete fine-tuned models can improve quality without increasing inference cost \citep{ref21}. Other merging methods address interference between parameter updates \citep{ref22}.

Let \ensuremath{\theta_{\mathrm{GRPO}}} be the reward-optimized model, \ensuremath{\theta_{\mathrm{anchor}}} the Stage-2 checkpoint that initializes HQ-SFT, and \ensuremath{\theta_{\mathrm{HQ}}} the resulting high-quality continuation model. The coefficient \ensuremath{\lambda} controls how much of the HQ-SFT update we add to the GRPO weights.

\begin{equation}\label{eq:supervised-transfer}
\Delta_{\mathrm{HQ}} = \theta_{\mathrm{HQ}}-\theta_{\mathrm{anchor}},\qquad
\theta_{\mathrm{composed}} = \theta_{\mathrm{GRPO}}+\lambda\Delta_{\mathrm{HQ}}.
\end{equation}
Section 5.1 compares five values from 0 (GRPO alone) to 1 (the full update) in increments of 0.25. All models share architecture, tokenizer, and parameter alignment. Arithmetic is performed in FP32 and the resulting weights are serialized in BF16, with no additional inference-time branch or ensemble. This is an application of weight-update composition to related supervised and reward-optimized translation models.

\FloatBarrier\Needspace{5\baselineskip}\section{Evaluation}
This section evaluates the final model versions. Section 5.1 separately analyzes development-stage update-composition experiments.

\FloatBarrier\Needspace{5\baselineskip}\subsection{Benchmarks and aggregation}
We evaluate FLORES devtest \citep{ref37,ref2} over all 33 supported languages and script variants, yielding 33\ensuremath{\times}32=1,056 directions. Each direction contains 1,012 examples, for 1.069M translations per model.

Matched-coverage comparisons exclude Traditional Chinese because XCOMET-XXL exhibited unstable scores for closely similar Simplified-to-Traditional conversions. We apply the same exclusion to every model. The resulting 32-language set contains 992 directions: 62 involving English and 930 non-English directions. Simplified Chinese bidirectional evaluation covers 62 directions and overlaps these groups.

WMT24++ supplies a complementary English-to-many evaluation \citep{ref6}. Our supported evaluation subset contains 28 directions, each with 960 examples, for 26.9K translations per model. These examples share 170 source documents. It is a separate benchmark with narrower directional coverage, not another all-pairs evaluation.

For every headline score, we first calculate a direction score and then take the arithmetic mean across directions. We compare models only over the same direction set.

\FloatBarrier\Needspace{5\baselineskip}\subsection{Metrics and generation}
We report lexical overlap with spBLEU \citep{ref26,ref27,ref37} and chrF++ \citep{ref10}. COMETKiwi-XXL provides reference-free quality estimation \citep{ref7}. XCOMET-XXL is evaluated with and without a reference \citep{ref8}. MetricX-24-XL uses the \texttt{google/metricx-24-hybrid-xl-v2p6} checkpoint in reference-based mode \citep{ref9}. COMET-family scores are multiplied by 100; MetricX remains on its native lower-is-better scale. Lexical metrics are corpus scores calculated per direction. We preserve tokenizer and scoring configuration identities when aggregating results. VoxNexus uses greedy generation with a 512-token output cap. Baselines follow their respective official prompting and generation recommendations. Model revisions, evaluation settings, and reproduction scripts are available in our \href{https://github.com/VoxNexusAI/voxnexus-mt.cpp/tree/master/evaluation}{evaluation repository}. Neural scoring uses FP32 model weights with FP16 automatic mixed precision.

We compare against 13 translation-specialized and general-purpose baselines. The specialized set includes Tower-Plus-2B, GemmaX2-28-2B-v0.2, MiLMMT-46-1B-v1.0, and TranslateGemma-4B \citep{ref17,ref18,ref19,ref20}. PLaMo-3-Translate contributes 0.8B and 2B variants \citep{ref29}. Hy-MT2-1.8B and Index-Translate-2B provide additional specialized comparisons \citep{ref33,ref34}. We also include Hy-MT3-1.8B \citep{ref36}. Encoder--decoder baselines are NLLB-200-Distilled-600M and NLLB-200-1.3B \citep{ref2}. Gemma-3-1B-IT and Qwen3.5-2B represent compact general-purpose models \citep{ref30,ref31}.

Table 4 uses five shared language sets, with all ordered FLORES pairs and available WMT24++ English-to-target directions within each set. The two 28-language sets have different membership and are evaluated separately. Appendix A lists the language names, codes, and evaluation-set membership. The largest set covers 992 FLORES and 27 WMT directions.

\FloatBarrier\Needspace{5\baselineskip}\subsection{Comparison with Open-Source Models}
Table 4 compares VoxNexus-MT-0.6B with 13 evaluated non-quantized baseline models. Each block has a fixed shared language set, and our scores are recomputed on that same set.

\begin{table}[!htbp]
\centering
\small\setlength{\tabcolsep}{4pt}\renewcommand{\arraystretch}{1.15}
\begin{tabular}{@{}lrrrr@{}}\toprule
\textbf{Block} & \textbf{Comparison family} & \textbf{Languages} & \textbf{FLORES all pairs} & \textbf{WMT directions} \\ \midrule
C15 & Tower-Plus & 15 & 210 & 14 \\
C27 & GemmaX2-28 & 27 & 702 & 22 \\
C28-M & MiLMMT-46 & 28 & 756 & 23 \\
C28-P & PLaMo-3-Translate & 28 & 756 & 23 \\
C32 & Broad-coverage baselines & 32 & 992 & 27 \\
\bottomrule\end{tabular}
\end{table}

\begin{table}[!htbp]
\centering
\ReportTableCaption{Table 4}{Translation quality on matched coverage sets.}
\fontsize{8.5}{10.4}\selectfont\setlength{\tabcolsep}{1.9pt}\renewcommand{\arraystretch}{1.08}
\begin{tabular}{@{}lrrrrrr@{\hspace{8pt}}rrrrrr@{}}\toprule
\multicolumn{1}{l}{Model} & \multicolumn{6}{c}{WMT24++ EN \ensuremath{\rightarrow} others} & \multicolumn{6}{c}{FLORES all pairs} \\
\cmidrule(lr){2-7}\cmidrule(lr){8-13}
 & spB $\uparrow$ & chrF $\uparrow$ & CK $\uparrow$ & XC-r $\uparrow$ & XC-q $\uparrow$ & MX $\downarrow$ & spB $\uparrow$ & chrF $\uparrow$ & CK $\uparrow$ & XC-r $\uparrow$ & XC-q $\uparrow$ & MX $\downarrow$ \\ \midrule
\addlinespace[3pt]
\multicolumn{1}{l}{\textbf{C15 \textperiodcentered{} 15 languages}} & \multicolumn{6}{c}{\textbf{14 directions}} & \multicolumn{6}{c}{\textbf{210 directions}} \\
Tower-Plus-2B & \underline{29.68} & \textbf{47.95} & \underline{75.41} & \underline{78.42} & \underline{81.89} & \underline{4.201} & \underline{28.00} & \underline{44.96} & \underline{81.20} & \underline{87.14} & \underline{82.52} & \underline{2.924} \\
VoxNexus-MT-0.6B BF16 & \textbf{30.44} & \underline{47.40} & \textbf{79.89} & \textbf{85.11} & \textbf{87.74} & \textbf{3.370} & \textbf{28.68} & \textbf{45.47} & \textbf{82.59} & \textbf{89.94} & \textbf{85.30} & \textbf{2.704} \\
\addlinespace[3pt]
\multicolumn{1}{l}{\textbf{C27 \textperiodcentered{} 27 languages}} & \multicolumn{6}{c}{\textbf{22 directions}} & \multicolumn{6}{c}{\textbf{702 directions}} \\
GemmaX2-28-2B-v0.2 & \textbf{31.96} & \textbf{49.57} & \underline{77.31} & \underline{79.53} & \underline{82.43} & \underline{3.870} & \textbf{27.49} & \underline{44.82} & \underline{77.38} & \underline{81.82} & \underline{74.90} & \underline{3.086} \\
VoxNexus-MT-0.6B BF16 & \underline{30.08} & \underline{48.06} & \textbf{80.20} & \textbf{84.48} & \textbf{86.93} & \textbf{3.271} & \underline{26.78} & \textbf{44.90} & \textbf{78.66} & \textbf{84.88} & \textbf{77.17} & \textbf{2.806} \\
\addlinespace[3pt]
\multicolumn{1}{l}{\textbf{C28-M \textperiodcentered{} 28 languages}} & \multicolumn{6}{c}{\textbf{23 directions}} & \multicolumn{6}{c}{\textbf{756 directions}} \\
MiLMMT-46-1B-v1.0 & \underline{27.23} & \underline{46.43} & \underline{74.54} & \underline{75.59} & \underline{79.18} & \underline{4.137} & \underline{23.20} & \underline{41.86} & \underline{74.13} & \underline{76.40} & \underline{71.15} & \underline{3.581} \\
VoxNexus-MT-0.6B BF16 & \textbf{29.65} & \textbf{47.85} & \textbf{80.11} & \textbf{83.98} & \textbf{86.53} & \textbf{3.288} & \textbf{26.53} & \textbf{44.75} & \textbf{77.68} & \textbf{84.40} & \textbf{76.72} & \textbf{2.833} \\
\addlinespace[3pt]
\multicolumn{1}{l}{\textbf{C28-P \textperiodcentered{} 28 languages}} & \multicolumn{6}{c}{\textbf{23 directions}} & \multicolumn{6}{c}{\textbf{756 directions}} \\
PLaMo-3-Translate-0.8B & \underline{30.14} & \underline{47.53} & 72.26 & 74.38 & 77.82 & 4.445 & 22.83 & 40.98 & 68.22 & 71.56 & 67.73 & 4.414 \\
PLaMo-3-Translate-2B & \textbf{31.76} & \textbf{48.80} & \underline{76.74} & \underline{79.35} & \underline{82.24} & \underline{3.810} & \textbf{25.85} & \underline{43.33} & \underline{73.04} & \underline{79.33} & \underline{74.03} & \underline{3.388} \\
VoxNexus-MT-0.6B BF16 & 28.67 & 46.76 & \textbf{79.03} & \textbf{83.47} & \textbf{86.16} & \textbf{3.211} & \underline{25.64} & \textbf{43.67} & \textbf{74.33} & \textbf{84.01} & \textbf{77.09} & \textbf{2.867} \\
\addlinespace[3pt]
\multicolumn{1}{l}{\textbf{C32 \textperiodcentered{} 32 languages}} & \multicolumn{6}{c}{\textbf{27 directions}} & \multicolumn{6}{c}{\textbf{992 directions}} \\
NLLB-200-Distilled-600M & 21.41 & 39.70 & 54.91 & 58.97 & 62.88 & 7.141 & 20.47 & 39.09 & 62.48 & 65.71 & 60.86 & 5.559 \\
NLLB-200-1.3B & 24.16 & 42.00 & 59.79 & 62.87 & 66.67 & 6.360 & 23.26 & 41.21 & 66.93 & 71.42 & 65.46 & 4.638 \\
Gemma-3-1B-IT & 19.23 & 38.41 & 53.38 & 54.11 & 58.65 & 7.737 & 10.68 & 26.42 & 48.87 & 47.88 & 48.85 & 8.289 \\
Qwen3.5-2B & 18.62 & 38.39 & 56.26 & 56.25 & 60.20 & 7.609 & 11.16 & 27.86 & 48.19 & 47.27 & 46.94 & 8.466 \\
TranslateGemma-4B & 26.33 & 45.45 & 77.05 & 78.68 & 81.94 & 3.798 & 21.57 & 40.72 & 71.10 & 76.18 & 69.43 & 3.748 \\
Index-Translate-2B BF16 & \underline{30.01} & \underline{48.14} & 75.86 & 77.35 & 80.56 & 4.251 & 22.46 & 41.32 & 71.10 & 74.20 & 70.27 & 4.216 \\
Hy-MT2-1.8B BF16 & 28.42 & 46.69 & \underline{77.48} & \underline{81.35} & \underline{84.00} & \underline{3.683} & 23.06 & 41.78 & 73.29 & \underline{79.26} & \underline{74.03} & \underline{3.482} \\
Hy-MT3-1.8B BF16 & \textbf{31.38} & \textbf{49.07} & 76.18 & 77.59 & 80.43 & 4.023 & \underline{24.56} & \underline{42.93} & \underline{73.77} & 78.64 & 73.80 & 3.516 \\
VoxNexus-MT-0.6B BF16 & 29.16 & 47.52 & \textbf{79.16} & \textbf{83.40} & \textbf{86.13} & \textbf{3.369} & \textbf{26.25} & \textbf{44.49} & \textbf{75.24} & \textbf{84.19} & \textbf{76.82} & \textbf{2.942} \\
\bottomrule\end{tabular}
\par\VNTableNote{Columns list spB = spBLEU \ensuremath{\uparrow}, chrF = chrF++ \ensuremath{\uparrow}, CK = COMETKiwi-XXL \ensuremath{\uparrow}, XC-r / XC-q = XCOMET-XXL with / without references \ensuremath{\uparrow}, MX = MetricX-24-XL \ensuremath{\downarrow}. Bold/underline mark the best/second-best unrounded scores per block and metric. Traditional Chinese is excluded; subgroup results appear in Appendix D.}
\end{table}\FloatBarrier

\textbf{Broad multilingual quality at compact scale.} VoxNexus-MT-0.6B leads on all four neural metrics across both benchmarks in every matched coverage block. Across the 992 FLORES directions in C32, it ranks first among the nine models on all six metrics, including spBLEU (26.25 vs. 24.56 for Hy-MT3-1.8B) and chrF++ (44.49 vs. 42.93). Hy-MT2-1.8B is the strongest baseline on the four WMT24++ neural metrics, with a COMETKiwi-XXL score of 77.48 compared with 79.16 for VoxNexus.

\textbf{Architecture scale and specialization.} At a similar parameter count, VoxNexus-MT-0.6B scores 75.24 on C32 FLORES COMETKiwi-XXL compared with 62.48 for NLLB-200-Distilled-600M. It also outperforms TranslateGemma-4B on all six metrics on both C32 benchmarks. Against PLaMo-3-Translate-2B on C28-P, COMETKiwi-XXL scores are 74.33 vs. 73.04 on FLORES and 79.03 vs. 76.74 on WMT24++.

\textbf{Where the ranking differs.} Neural-metric leadership does not imply uniformly stronger lexical overlap. GemmaX2 and PLaMo-3-Translate-2B have higher FLORES spBLEU on their respective intersections, and Hy-MT3 BF16 leads C32 WMT24++ spBLEU and chrF++. The gap also depends on language role: against GemmaX2 on C27, English-bidirectional COMETKiwi-XXL is nearly tied (88.21 versus 88.10), while the Chinese-bidirectional gap is larger (80.41 versus 78.93). The English and Chinese subgroup results in Appendix D complement the global ranking when choosing a model for a particular translation workload.

\FloatBarrier\Needspace{5\baselineskip}\subsection{QAT Deployment: Q4\_0 and SPT1}
We evaluate two QAT variants of the 631M model. We release Q4\_0 as an open-weight model and provide SPT1 through the VoxNexus on-device SDK. Q4\_0 uses the standard GGUF format and occupies 346.04 MiB. SPT1 (Sparse-Pair Ternary 1-bit) is a mixed-precision format with 1.016-bit MLP weights, 4-bit Q4\_0 attention weights, and 3-bit groupwise affine-quantized tied embeddings/output projections (GQ3, group size 128), producing a 159.99 MiB package. Q4\_0 uses cross-entropy (CE) loss during QAT. SPT1 combines CE with the Confidence-Aware Kullback--Leibler Divergence (CAKLD) objective introduced by BitDistiller, applied through self-distillation \citep{ref35}. Both variants also undergo independent GRPO training at their respective quantization precisions. We plan to describe the SPT1 encoding and training methods in a future paper.

Tables 6(a)--6(b) and D2--D3 report absolute scores followed by \ensuremath{\Delta} = quantized \ensuremath{-} corresponding BF16 on the same directions. Positive \ensuremath{\Delta} indicates improvement except for MetricX, where lower is better. Bold and underline mark the best and second-best absolute scores among quantized models, using unrounded values. Metric order follows Table 4.

Table 5 reports BF16 weight sizes, complete quantized package sizes and effective bits per weight. Figure 1 compares quality and storage on the shared C28-P language set.

\begin{table}[!htbp]
\centering
\ReportTableCaption{Table 5}{Model storage and effective bits per weight.}
\small\setlength{\tabcolsep}{4pt}\renewcommand{\arraystretch}{1.15}
\begin{tabular}{@{}lrrrr@{}}\toprule
\textbf{Model} & \textbf{Quantization approach} & \textbf{Parameters} & \textbf{Storage (MiB)} & \textbf{Tensor bpw} \\ \midrule
VoxNexus-MT-0.6B BF16 & --- & 631M & 1,203.29\ensuremath{\dagger} & 16.000 \\
VoxNexus-MT-0.6B Q4\_0 & QAT & 631M & 346.04 & 4.504 \\
VoxNexus-MT-0.6B SPT1 & QAT & 631M & 159.99 & 1.837 \\
Hy-MT2-1.8B BF16 & --- & 1,791M & 3,416.21\ensuremath{\dagger} & 16.000 \\
Hy-MT2-1.8B 2bit & QAT & 1,791M & 572.71 & 2.660 \\
Hy-MT2-1.8B 1.25bit & QAT & 1,791M & 440.46 & 2.040 \\
Hy-MT3-1.8B BF16 & --- & 1,791M & 3,416.21\ensuremath{\dagger} & 16.000 \\
Hy-MT3-1.8B Q4\_K\_M & PTQ & 1,791M & 1,285.97 & 6.000 \\
Index-Translate-2B BF16 & --- & 1,943M & 3,705.32\ensuremath{\dagger} & 16.000 \\
Index-Translate-2B Q4\_K\_S & PTQ & 1,943M & 1,188.57 & 5.087 \\
PLaMo-3-Translate-0.8B BF16 & --- & 890M & 1,698.20\ensuremath{\dagger} & 16.000 \\
PLaMo-3-Translate-0.8B Q2\_K & PTQ & 890M & 391.14 & 3.662 \\
PLaMo-3-Translate-0.8B Q4\_0 & PTQ & 890M & 522.18 & 4.896 \\
PLaMo-3-Translate-2B BF16 & --- & 2,879M & 5,490.49\ensuremath{\dagger} & 16.000 \\
PLaMo-3-Translate-2B Q2\_K & PTQ & 2,879M & 1,168.83 & 3.399 \\
PLaMo-3-Translate-2B Q4\_0 & PTQ & 2,879M & 1,619.89 & 4.713 \\
\bottomrule\end{tabular}
\par\VNTableNote{Quantized sizes are GGUF packages including tokenizer and container; BF16 sizes are independent weight payloads (marked \ensuremath{\dagger}). Tensor bpw excludes tokenizer/container, includes quantization metadata and tensor-region alignment, and is averaged over all model parameters.}
\end{table}

\textbf{Storage efficiency.} At 346.04~MiB, Q4\_0 is smaller than every competing quantized package in Table 5, including PLaMo-3-Translate-0.8B Q2\_K (391.14~MiB) and Hy-MT2-1.8B 1.25-bit (440.46~MiB). It occupies 21--29\% of the space required by the 1.8B--2B-class Q4 baselines. Reducing the parameter count can therefore yield a smaller package even at a higher nominal bit width.

SPT1 averages 1.837 bits per weight across all tensors, including quantization metadata. Its tokenizer and container account for 13.65\% of the package.

\begin{table}[!htbp]\centering
\ReportTableCaption{Table 6(a)}{Quantized translation quality on C32: 992 FLORES directions and 27 WMT24++ directions.}
\fontsize{8.5}{10.5}\selectfont\setlength{\tabcolsep}{2.1pt}\begin{tabular}{@{}lrrrrrr@{\hspace{8pt}}rrrrrr@{}}\toprule
\textbf{Model / method} & \multicolumn{6}{c}{WMT24++ EN \ensuremath{\rightarrow} others} & \multicolumn{6}{c}{FLORES all pairs} \\ \cmidrule(lr){2-7}\cmidrule(lr){8-13}
 & spB $\uparrow$ & chrF $\uparrow$ & CK $\uparrow$ & XC-r $\uparrow$ & XC-q $\uparrow$ & MX $\downarrow$ & spB $\uparrow$ & chrF $\uparrow$ & CK $\uparrow$ & XC-r $\uparrow$ & XC-q $\uparrow$ & MX $\downarrow$ \\ \midrule
VoxNexus-MT-0.6B Q4\_0 & 29.36 & 47.58 & \textbf{79.08} & \textbf{83.31} & \textbf{85.93} & \textbf{3.397} & \textbf{26.66} & \textbf{44.64} & \textbf{74.88} & \textbf{83.87} & \textbf{76.04} & \textbf{2.980} \\
{\fontsize{7.5}{9}\selectfont QAT \textperiodcentered{} \ensuremath{\Delta} BF16} & {\fontsize{7.5}{9}\selectfont +0.20} & {\fontsize{7.5}{9}\selectfont +0.06} & {\fontsize{7.5}{9}\selectfont -0.08} & {\fontsize{7.5}{9}\selectfont -0.08} & {\fontsize{7.5}{9}\selectfont -0.19} & {\fontsize{7.5}{9}\selectfont +0.028} & {\fontsize{7.5}{9}\selectfont +0.41} & {\fontsize{7.5}{9}\selectfont +0.15} & {\fontsize{7.5}{9}\selectfont -0.36} & {\fontsize{7.5}{9}\selectfont -0.32} & {\fontsize{7.5}{9}\selectfont -0.78} & {\fontsize{7.5}{9}\selectfont +0.038} \\
\addlinespace[4pt]
VoxNexus-MT-0.6B SPT1 & 28.43 & 47.08 & \underline{78.21} & \underline{82.05} & \underline{85.12} & \underline{3.563} & \underline{25.19} & \underline{43.66} & \underline{74.40} & \underline{82.52} & \underline{75.58} & \underline{3.149} \\
{\fontsize{7.5}{9}\selectfont QAT \textperiodcentered{} \ensuremath{\Delta} BF16} & {\fontsize{7.5}{9}\selectfont -0.74} & {\fontsize{7.5}{9}\selectfont -0.45} & {\fontsize{7.5}{9}\selectfont -0.95} & {\fontsize{7.5}{9}\selectfont -1.35} & {\fontsize{7.5}{9}\selectfont -1.00} & {\fontsize{7.5}{9}\selectfont +0.194} & {\fontsize{7.5}{9}\selectfont -1.06} & {\fontsize{7.5}{9}\selectfont -0.83} & {\fontsize{7.5}{9}\selectfont -0.84} & {\fontsize{7.5}{9}\selectfont -1.67} & {\fontsize{7.5}{9}\selectfont -1.24} & {\fontsize{7.5}{9}\selectfont +0.206} \\
\addlinespace[4pt]
Hy-MT2-1.8B 2bit & \underline{29.76} & \underline{47.80} & 76.16 & 79.11 & 81.90 & 3.886 & 22.87 & 41.75 & 71.60 & 76.45 & 71.81 & 3.777 \\
{\fontsize{7.5}{9}\selectfont QAT \textperiodcentered{} \ensuremath{\Delta} BF16} & {\fontsize{7.5}{9}\selectfont +1.34} & {\fontsize{7.5}{9}\selectfont +1.12} & {\fontsize{7.5}{9}\selectfont -1.32} & {\fontsize{7.5}{9}\selectfont -2.24} & {\fontsize{7.5}{9}\selectfont -2.10} & {\fontsize{7.5}{9}\selectfont +0.204} & {\fontsize{7.5}{9}\selectfont -0.20} & {\fontsize{7.5}{9}\selectfont -0.04} & {\fontsize{7.5}{9}\selectfont -1.68} & {\fontsize{7.5}{9}\selectfont -2.81} & {\fontsize{7.5}{9}\selectfont -2.22} & {\fontsize{7.5}{9}\selectfont +0.295} \\
\addlinespace[4pt]
Hy-MT2-1.8B 1.25bit & 28.83 & 47.03 & 77.10 & 81.68 & 84.07 & 3.625 & 21.99 & 41.18 & 71.65 & 77.78 & 72.70 & 3.632 \\
{\fontsize{7.5}{9}\selectfont QAT \textperiodcentered{} \ensuremath{\Delta} BF16} & {\fontsize{7.5}{9}\selectfont +0.41} & {\fontsize{7.5}{9}\selectfont +0.34} & {\fontsize{7.5}{9}\selectfont -0.38} & {\fontsize{7.5}{9}\selectfont +0.33} & {\fontsize{7.5}{9}\selectfont +0.08} & {\fontsize{7.5}{9}\selectfont -0.058} & {\fontsize{7.5}{9}\selectfont -1.07} & {\fontsize{7.5}{9}\selectfont -0.61} & {\fontsize{7.5}{9}\selectfont -1.63} & {\fontsize{7.5}{9}\selectfont -1.49} & {\fontsize{7.5}{9}\selectfont -1.32} & {\fontsize{7.5}{9}\selectfont +0.150} \\
\addlinespace[4pt]
Hy-MT3-1.8B Q4\_K\_M & \textbf{30.93} & \textbf{48.76} & 75.64 & 76.99 & 79.94 & 4.104 & 24.02 & 42.56 & 73.28 & 77.71 & 73.11 & 3.640 \\
{\fontsize{7.5}{9}\selectfont PTQ \textperiodcentered{} \ensuremath{\Delta} BF16} & {\fontsize{7.5}{9}\selectfont -0.45} & {\fontsize{7.5}{9}\selectfont -0.31} & {\fontsize{7.5}{9}\selectfont -0.53} & {\fontsize{7.5}{9}\selectfont -0.60} & {\fontsize{7.5}{9}\selectfont -0.49} & {\fontsize{7.5}{9}\selectfont +0.081} & {\fontsize{7.5}{9}\selectfont -0.55} & {\fontsize{7.5}{9}\selectfont -0.37} & {\fontsize{7.5}{9}\selectfont -0.49} & {\fontsize{7.5}{9}\selectfont -0.94} & {\fontsize{7.5}{9}\selectfont -0.70} & {\fontsize{7.5}{9}\selectfont +0.124} \\
\addlinespace[4pt]
Index-Translate-2B Q4\_K\_S & 29.36 & 47.66 & 74.96 & 76.41 & 79.79 & 4.397 & 19.40 & 38.41 & 64.71 & 65.86 & 62.85 & 5.340 \\
{\fontsize{7.5}{9}\selectfont PTQ \textperiodcentered{} \ensuremath{\Delta} BF16} & {\fontsize{7.5}{9}\selectfont -0.65} & {\fontsize{7.5}{9}\selectfont -0.47} & {\fontsize{7.5}{9}\selectfont -0.90} & {\fontsize{7.5}{9}\selectfont -0.94} & {\fontsize{7.5}{9}\selectfont -0.77} & {\fontsize{7.5}{9}\selectfont +0.147} & {\fontsize{7.5}{9}\selectfont -3.06} & {\fontsize{7.5}{9}\selectfont -2.92} & {\fontsize{7.5}{9}\selectfont -6.39} & {\fontsize{7.5}{9}\selectfont -8.34} & {\fontsize{7.5}{9}\selectfont -7.42} & {\fontsize{7.5}{9}\selectfont +1.124} \\
\bottomrule\end{tabular}\par\VNTableNote{Subgroup results appear in Table D2.}
\end{table}

\begin{figure}[!htbp]\centering
\includegraphics[width=1.0\linewidth]{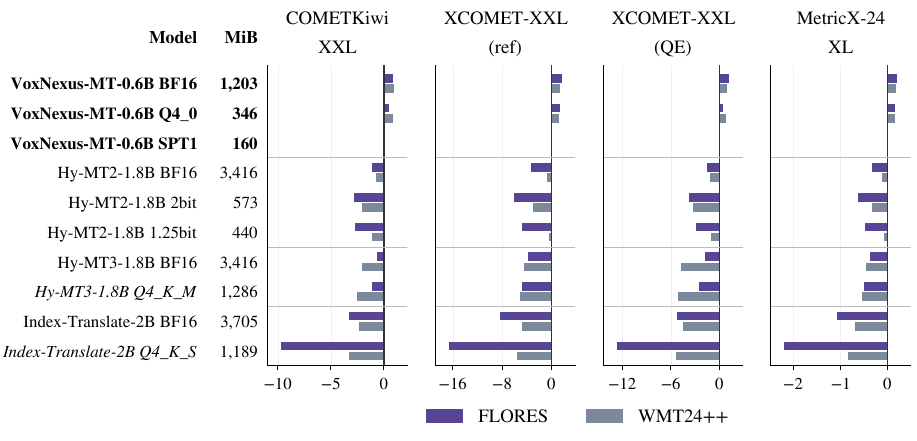}
\caption{Neural score differences from SPT1 on C32. Positive favors the row model (MetricX reversed). Bold marks VoxNexus (open-weight BF16 and Q4\_0, SDK-only SPT1). Italics mark PTQ. Sizes follow Table 5.}\end{figure}

\textbf{Q4\_0 at 346~MiB.} On C32, Q4\_0 trails our BF16 model by only 0.36 COMETKiwi-XXL points on FLORES and 0.08 on WMT24++. Both spBLEU and chrF++ improve slightly.

On both C32 benchmarks, Q4\_0 and SPT1 each outperform all eight non-quantized baselines in Table 4 on all four neural metrics. Even the 159.99~MiB SPT1 model scores 74.40 on FLORES COMETKiwi-XXL, compared with 73.77 for Hy-MT3-1.8B BF16 (3,416~MiB of weights).

Q4\_0 outperforms Hy-MT3-1.8B Q4\_K\_M on 989 of 992 FLORES directions (99.7\%) by mean reference-based XCOMET-XXL score. The count is also 989 for MetricX-24-XL. Hy-MT3-1.8B Q4\_K\_M leads on WMT24++ spBLEU and chrF++.

\textbf{SPT1 at 160~MiB.} SPT1 reduces package size by 53.8\% relative to Q4\_0. Compared with Hy-MT2-1.8B 1.25-bit, it uses 36.3\% of the storage (159.99 vs. 440.46~MiB) and scores higher on COMETKiwi-XXL on FLORES (74.40 vs. 71.65) and WMT24++ (78.21 vs. 77.10). Figure 4 shows differences relative to SPT1.

\begin{table}[!htbp]\centering
\ReportTableCaption{Table 6(b)}{Quantized translation quality on C28-P: 756 FLORES directions and 23 WMT24++ directions.}
\fontsize{8.5}{10.5}\selectfont\setlength{\tabcolsep}{2.1pt}\begin{tabular}{@{}lrrrrrr@{\hspace{8pt}}rrrrrr@{}}\toprule
\textbf{Model / method} & \multicolumn{6}{c}{WMT24++ EN \ensuremath{\rightarrow} others} & \multicolumn{6}{c}{FLORES all pairs} \\ \cmidrule(lr){2-7}\cmidrule(lr){8-13}
 & spB $\uparrow$ & chrF $\uparrow$ & CK $\uparrow$ & XC-r $\uparrow$ & XC-q $\uparrow$ & MX $\downarrow$ & spB $\uparrow$ & chrF $\uparrow$ & CK $\uparrow$ & XC-r $\uparrow$ & XC-q $\uparrow$ & MX $\downarrow$ \\ \midrule
VoxNexus-MT-0.6B Q4\_0 & 28.80 & 46.76 & \textbf{78.98} & \textbf{83.40} & \textbf{85.96} & \textbf{3.230} & \textbf{26.02} & \textbf{43.80} & \textbf{73.95} & \textbf{83.67} & \textbf{76.30} & \textbf{2.905} \\
{\fontsize{7.5}{9}\selectfont QAT \textperiodcentered{} \ensuremath{\Delta} BF16} & {\fontsize{7.5}{9}\selectfont +0.12} & {\fontsize{7.5}{9}\selectfont 0.00} & {\fontsize{7.5}{9}\selectfont -0.05} & {\fontsize{7.5}{9}\selectfont -0.07} & {\fontsize{7.5}{9}\selectfont -0.20} & {\fontsize{7.5}{9}\selectfont +0.019} & {\fontsize{7.5}{9}\selectfont +0.38} & {\fontsize{7.5}{9}\selectfont +0.14} & {\fontsize{7.5}{9}\selectfont -0.38} & {\fontsize{7.5}{9}\selectfont -0.34} & {\fontsize{7.5}{9}\selectfont -0.79} & {\fontsize{7.5}{9}\selectfont +0.038} \\
\addlinespace[4pt]
VoxNexus-MT-0.6B SPT1 & 27.90 & 46.29 & \underline{78.07} & \underline{82.11} & \underline{85.11} & \underline{3.396} & 24.58 & 42.84 & \underline{73.50} & \underline{82.32} & \underline{75.84} & \underline{3.071} \\
{\fontsize{7.5}{9}\selectfont QAT \textperiodcentered{} \ensuremath{\Delta} BF16} & {\fontsize{7.5}{9}\selectfont -0.78} & {\fontsize{7.5}{9}\selectfont -0.47} & {\fontsize{7.5}{9}\selectfont -0.96} & {\fontsize{7.5}{9}\selectfont -1.35} & {\fontsize{7.5}{9}\selectfont -1.04} & {\fontsize{7.5}{9}\selectfont +0.185} & {\fontsize{7.5}{9}\selectfont -1.07} & {\fontsize{7.5}{9}\selectfont -0.83} & {\fontsize{7.5}{9}\selectfont -0.82} & {\fontsize{7.5}{9}\selectfont -1.68} & {\fontsize{7.5}{9}\selectfont -1.25} & {\fontsize{7.5}{9}\selectfont +0.204} \\
\addlinespace[4pt]
Hy-MT2-1.8B 2bit & 29.19 & 46.98 & 76.21 & 79.14 & 81.88 & 3.715 & 22.28 & 40.93 & 70.83 & 76.15 & 71.97 & 3.686 \\
{\fontsize{7.5}{9}\selectfont QAT \textperiodcentered{} \ensuremath{\Delta} BF16} & {\fontsize{7.5}{9}\selectfont +1.32} & {\fontsize{7.5}{9}\selectfont +1.12} & {\fontsize{7.5}{9}\selectfont -1.18} & {\fontsize{7.5}{9}\selectfont -2.12} & {\fontsize{7.5}{9}\selectfont -2.00} & {\fontsize{7.5}{9}\selectfont +0.175} & {\fontsize{7.5}{9}\selectfont -0.19} & {\fontsize{7.5}{9}\selectfont -0.02} & {\fontsize{7.5}{9}\selectfont -1.58} & {\fontsize{7.5}{9}\selectfont -2.80} & {\fontsize{7.5}{9}\selectfont -2.21} & {\fontsize{7.5}{9}\selectfont +0.278} \\
\addlinespace[4pt]
Hy-MT2-1.8B 1.25bit & 28.08 & 46.05 & 76.93 & 81.60 & 83.99 & 3.484 & 21.39 & 40.33 & 70.75 & 77.45 & 72.84 & 3.552 \\
{\fontsize{7.5}{9}\selectfont QAT \textperiodcentered{} \ensuremath{\Delta} BF16} & {\fontsize{7.5}{9}\selectfont +0.20} & {\fontsize{7.5}{9}\selectfont +0.19} & {\fontsize{7.5}{9}\selectfont -0.45} & {\fontsize{7.5}{9}\selectfont +0.34} & {\fontsize{7.5}{9}\selectfont +0.12} & {\fontsize{7.5}{9}\selectfont -0.056} & {\fontsize{7.5}{9}\selectfont -1.08} & {\fontsize{7.5}{9}\selectfont -0.62} & {\fontsize{7.5}{9}\selectfont -1.65} & {\fontsize{7.5}{9}\selectfont -1.50} & {\fontsize{7.5}{9}\selectfont -1.35} & {\fontsize{7.5}{9}\selectfont +0.144} \\
\addlinespace[4pt]
Hy-MT3-1.8B Q4\_K\_M & 30.30 & \underline{47.93} & 75.75 & 76.89 & 79.85 & 3.931 & 23.36 & 41.72 & 72.55 & 77.34 & 73.23 & 3.557 \\
{\fontsize{7.5}{9}\selectfont PTQ \textperiodcentered{} \ensuremath{\Delta} BF16} & {\fontsize{7.5}{9}\selectfont -0.48} & {\fontsize{7.5}{9}\selectfont -0.33} & {\fontsize{7.5}{9}\selectfont -0.51} & {\fontsize{7.5}{9}\selectfont -0.63} & {\fontsize{7.5}{9}\selectfont -0.50} & {\fontsize{7.5}{9}\selectfont +0.074} & {\fontsize{7.5}{9}\selectfont -0.56} & {\fontsize{7.5}{9}\selectfont -0.38} & {\fontsize{7.5}{9}\selectfont -0.49} & {\fontsize{7.5}{9}\selectfont -0.97} & {\fontsize{7.5}{9}\selectfont -0.74} & {\fontsize{7.5}{9}\selectfont +0.125} \\
\addlinespace[4pt]
Index-Translate-2B Q4\_K\_S & 28.88 & 46.93 & 75.03 & 76.26 & 79.65 & 4.239 & 18.37 & 37.23 & 63.13 & 64.26 & 61.86 & 5.398 \\
{\fontsize{7.5}{9}\selectfont PTQ \textperiodcentered{} \ensuremath{\Delta} BF16} & {\fontsize{7.5}{9}\selectfont -0.64} & {\fontsize{7.5}{9}\selectfont -0.47} & {\fontsize{7.5}{9}\selectfont -0.88} & {\fontsize{7.5}{9}\selectfont -0.98} & {\fontsize{7.5}{9}\selectfont -0.78} & {\fontsize{7.5}{9}\selectfont +0.147} & {\fontsize{7.5}{9}\selectfont -3.34} & {\fontsize{7.5}{9}\selectfont -3.18} & {\fontsize{7.5}{9}\selectfont -7.07} & {\fontsize{7.5}{9}\selectfont -9.32} & {\fontsize{7.5}{9}\selectfont -8.37} & {\fontsize{7.5}{9}\selectfont +1.219} \\
\addlinespace[4pt]
PLaMo-3-Translate-0.8B Q2\_K & 25.15 & 43.54 & 59.32 & 61.79 & 65.46 & 6.827 & 15.21 & 34.57 & 50.58 & 50.43 & 48.28 & 8.264 \\
{\fontsize{7.5}{9}\selectfont PTQ \textperiodcentered{} \ensuremath{\Delta} BF16} & {\fontsize{7.5}{9}\selectfont -4.99} & {\fontsize{7.5}{9}\selectfont -3.99} & {\fontsize{7.5}{9}\selectfont -12.95} & {\fontsize{7.5}{9}\selectfont -12.59} & {\fontsize{7.5}{9}\selectfont -12.36} & {\fontsize{7.5}{9}\selectfont +2.382} & {\fontsize{7.5}{9}\selectfont -7.62} & {\fontsize{7.5}{9}\selectfont -6.41} & {\fontsize{7.5}{9}\selectfont -17.64} & {\fontsize{7.5}{9}\selectfont -21.14} & {\fontsize{7.5}{9}\selectfont -19.45} & {\fontsize{7.5}{9}\selectfont +3.850} \\
\addlinespace[4pt]
PLaMo-3-Translate-0.8B Q4\_0 & 29.67 & 47.26 & 71.29 & 73.29 & 76.73 & 4.619 & 22.18 & 40.51 & 67.02 & 69.80 & 66.26 & 4.687 \\
{\fontsize{7.5}{9}\selectfont PTQ \textperiodcentered{} \ensuremath{\Delta} BF16} & {\fontsize{7.5}{9}\selectfont -0.47} & {\fontsize{7.5}{9}\selectfont -0.28} & {\fontsize{7.5}{9}\selectfont -0.97} & {\fontsize{7.5}{9}\selectfont -1.10} & {\fontsize{7.5}{9}\selectfont -1.09} & {\fontsize{7.5}{9}\selectfont +0.174} & {\fontsize{7.5}{9}\selectfont -0.65} & {\fontsize{7.5}{9}\selectfont -0.47} & {\fontsize{7.5}{9}\selectfont -1.19} & {\fontsize{7.5}{9}\selectfont -1.76} & {\fontsize{7.5}{9}\selectfont -1.47} & {\fontsize{7.5}{9}\selectfont +0.273} \\
\addlinespace[4pt]
PLaMo-3-Translate-2B Q2\_K & \underline{30.47} & 47.84 & 73.64 & 76.06 & 79.28 & 4.372 & 23.63 & 41.68 & 69.81 & 74.09 & 69.80 & 4.175 \\
{\fontsize{7.5}{9}\selectfont PTQ \textperiodcentered{} \ensuremath{\Delta} BF16} & {\fontsize{7.5}{9}\selectfont -1.29} & {\fontsize{7.5}{9}\selectfont -0.96} & {\fontsize{7.5}{9}\selectfont -3.11} & {\fontsize{7.5}{9}\selectfont -3.29} & {\fontsize{7.5}{9}\selectfont -2.96} & {\fontsize{7.5}{9}\selectfont +0.562} & {\fontsize{7.5}{9}\selectfont -2.22} & {\fontsize{7.5}{9}\selectfont -1.65} & {\fontsize{7.5}{9}\selectfont -3.22} & {\fontsize{7.5}{9}\selectfont -5.25} & {\fontsize{7.5}{9}\selectfont -4.23} & {\fontsize{7.5}{9}\selectfont +0.787} \\
\addlinespace[4pt]
PLaMo-3-Translate-2B Q4\_0 & \textbf{31.75} & \textbf{48.74} & 76.35 & 79.06 & 81.99 & 3.859 & \underline{25.53} & \underline{43.07} & 72.65 & 78.65 & 73.58 & 3.489 \\
{\fontsize{7.5}{9}\selectfont PTQ \textperiodcentered{} \ensuremath{\Delta} BF16} & {\fontsize{7.5}{9}\selectfont -0.01} & {\fontsize{7.5}{9}\selectfont -0.06} & {\fontsize{7.5}{9}\selectfont -0.39} & {\fontsize{7.5}{9}\selectfont -0.29} & {\fontsize{7.5}{9}\selectfont -0.25} & {\fontsize{7.5}{9}\selectfont +0.049} & {\fontsize{7.5}{9}\selectfont -0.32} & {\fontsize{7.5}{9}\selectfont -0.25} & {\fontsize{7.5}{9}\selectfont -0.39} & {\fontsize{7.5}{9}\selectfont -0.68} & {\fontsize{7.5}{9}\selectfont -0.45} & {\fontsize{7.5}{9}\selectfont +0.101} \\
\bottomrule\end{tabular}\par\VNTableNote{Subgroup results appear in Table D3.}
\end{table}

\begin{figure}[!htbp]\centering
\includegraphics[width=1.0\linewidth]{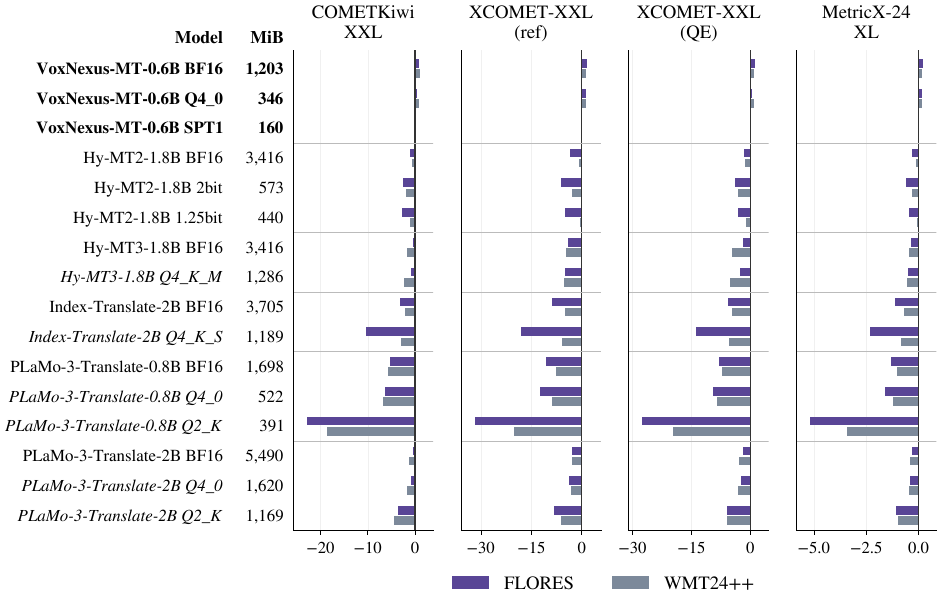}
\caption{Quality differences from SPT1 on C28-P: 756 FLORES and 23 WMT24++ directions. Conventions follow Figure 4.}\end{figure}

\textbf{Comparison with PLaMo-3-Translate.} On the 28 shared languages (Figure 5), both VoxNexus variants outperform all four quantized PLaMo models on all four neural metrics across both benchmarks. Against the 1,619.89~MiB PLaMo-3-Translate-2B Q4\_0, SPT1 scores 73.50 vs. 72.65 on FLORES COMETKiwi-XXL and 78.07 vs. 76.35 on WMT24++.

Across C32 and C28-P, Q4\_0 leads all evaluated quantized baselines on the four neural metrics. Rankings differ on lexical overlap: PLaMo-3-Translate-2B Q4\_0 leads on WMT24++ spBLEU and chrF++ in Table 6(b).

The effect of precision varies by model. For PLaMo-3-Translate-0.8B, FLORES COMETKiwi-XXL falls from 68.22 in BF16 to 67.02 in Q4\_0 and 50.58 in Q2\_K. Comparisons across families reflect the combined effects of architecture, training and quantization.

\FloatBarrier\Needspace{5\baselineskip}\subsection{On-Device Inference Performance}
We compare 16 deployments on six FLORES-200 inputs across four Android phones: Galaxy S24, Galaxy Z Flip4, Pixel 10, and Galaxy A34. Each phone runs short, medium, and long inputs in both English-to-Chinese and Chinese-to-English translation. Both VoxNexus variants use the full 128,219-entry output vocabulary. All conventional GGUF models use the same build of \href{https://github.com/VoxNexusAI/voxnexus-mt.cpp/tree/v0.1.3}{voxnexus-mt.cpp v0.1.3}. SPT1 and Hy-MT2 1.25-bit use dedicated runtimes. NLLB uses ONNX Runtime. Table 7(a) compares throughput, latency and memory use. Benchmarking instructions are available in the \href{https://github.com/VoxNexusAI/voxnexus-mt.cpp/tree/master/tools/voxnexus-mt/mobile-bench}{mobile benchmarking guide}; Appendix C details the measurement protocol.

\begin{table}[!htbp]\centering
\ReportTableCaption{Table 7(a)}{Single-thread inference averaged over four Android phones and six FLORES-200 inputs.}
\fontsize{8.5}{10}\selectfont\setlength{\tabcolsep}{3pt}\begin{tabular}{@{}lrrrrrr@{}}\toprule
Model / deployment & \shortstack[r]{Decode\\tok/s $\uparrow$} & \shortstack[r]{Relative\\throughput $\uparrow$} & \shortstack[r]{First token\\ms $\downarrow$} & \shortstack[r]{Request\\ms $\downarrow$} & \shortstack[r]{Output\\tokens} & \shortstack[r]{Mean peak\\PSS (MiB) $\downarrow$} \\ \midrule
VoxNexus-MT-0.6B & \textbf{118.50} & \textbf{1.196\ensuremath{\times}} & 651.5 & 1,561.1 & 87.7 & \textbf{284.8} \\
\multicolumn{7}{l}{\fontsize{7.5}{9}\selectfont SPT1 \textperiodcentered{} Ours (SDK)} \\
\addlinespace[1pt]
VoxNexus-MT-0.6B & \underline{99.10} & \underline{1.000\ensuremath{\times}} & \underline{486.9} & \underline{1,553.7} & 88.6 & \underline{443.0} \\
\multicolumn{7}{l}{\fontsize{7.5}{9}\selectfont Q4\_0 \textperiodcentered{} Ours (GGUF)} \\
\addlinespace[1pt]
NLLB-200-Distilled-600M & 63.08 & 0.637\ensuremath{\times} & \textbf{263.0} & \textbf{1,407.5} & 56.9 & 931.6 \\
\multicolumn{7}{l}{\fontsize{7.5}{9}\selectfont ORT int4 \textperiodcentered{} Converted ONNX} \\
\addlinespace[1pt]
NLLB-200-1.3B & 32.29 & 0.326\ensuremath{\times} & 753.0 & 3,248.8 & 65.2 & 1,526.4 \\
\multicolumn{7}{l}{\fontsize{7.5}{9}\selectfont ORT int4 \textperiodcentered{} Converted ONNX} \\
\addlinespace[1pt]
PLaMo-3-Translate-0.8B & 30.91 & 0.312\ensuremath{\times} & 1,015.9 & 4,654.5 & 92.7 & 665.0 \\
\multicolumn{7}{l}{\fontsize{7.5}{9}\selectfont Q4\_0 \textperiodcentered{} Official GGUF} \\
\addlinespace[1pt]
MiLMMT-46-1B-v1.0 & 25.98 & 0.262\ensuremath{\times} & 1,064.2 & 4,678.6 & 79.6 & 807.3 \\
\multicolumn{7}{l}{\fontsize{7.5}{9}\selectfont Q4\_0 \textperiodcentered{} Converted GGUF} \\
\addlinespace[1pt]
Hy-MT2-1.8B & 13.44 & 0.136\ensuremath{\times} & 2,169.4 & 8,812.8 & 75.6 & 1,163.6 \\
\multicolumn{7}{l}{\fontsize{7.5}{9}\selectfont Q4\_0 \textperiodcentered{} Converted GGUF} \\
\addlinespace[1pt]
Gemma-3-1B-IT QAT & 13.25 & 0.134\ensuremath{\times} & 1,181.7 & 8,041.2 & 80.7 & 1,065.4 \\
\multicolumn{7}{l}{\fontsize{7.5}{9}\selectfont Q4\_0 \textperiodcentered{} Official GGUF} \\
\addlinespace[1pt]
Hy-MT3-1.8B & 13.23 & 0.134\ensuremath{\times} & 2,181.3 & 8,997.0 & 76.0 & 1,165.2 \\
\multicolumn{7}{l}{\fontsize{7.5}{9}\selectfont Q4\_0 \textperiodcentered{} Converted GGUF} \\
\addlinespace[1pt]
Hy-MT2-1.8B & 12.04 & 0.122\ensuremath{\times} & 6,643.6 & 14,195.9 & 77.3 & 583.8 \\
\multicolumn{7}{l}{\fontsize{7.5}{9}\selectfont 1.25bit \textperiodcentered{} Official GGUF} \\
\addlinespace[1pt]
Qwen3.5-2B & 11.18 & 0.113\ensuremath{\times} & 2,432.8 & 11,017.9 & 83.1 & 1,309.2 \\
\multicolumn{7}{l}{\fontsize{7.5}{9}\selectfont Q4\_0 \textperiodcentered{} Converted GGUF} \\
\addlinespace[1pt]
Index-Translate-2B & 11.12 & 0.112\ensuremath{\times} & 2,495.3 & 10,706.1 & 79.0 & 1,304.3 \\
\multicolumn{7}{l}{\fontsize{7.5}{9}\selectfont Q4\_0 \textperiodcentered{} Converted GGUF} \\
\addlinespace[1pt]
Hy-MT3-1.8B & 9.94 & 0.100\ensuremath{\times} & 3,267.8 & 11,870.4 & 73.0 & 1,424.2 \\
\multicolumn{7}{l}{\fontsize{7.5}{9}\selectfont Q4\_K\_M \textperiodcentered{} Official GGUF} \\
\addlinespace[1pt]
PLaMo-3-Translate-2B & 9.59 & 0.097\ensuremath{\times} & 4,100.5 & 15,756.4 & 91.3 & 1,784.0 \\
\multicolumn{7}{l}{\fontsize{7.5}{9}\selectfont Q4\_0 \textperiodcentered{} Official GGUF} \\
\addlinespace[1pt]
Tower-Plus-2B & 8.56 & 0.086\ensuremath{\times} & 3,136.8 & 14,545.1 & 80.1 & 1,743.9 \\
\multicolumn{7}{l}{\fontsize{7.5}{9}\selectfont Q4\_0 \textperiodcentered{} Converted GGUF} \\
\addlinespace[1pt]
GemmaX2-28-2B-v0.2 & 8.53 & 0.086\ensuremath{\times} & 2,780.7 & 14,646.4 & 84.4 & 1,754.0 \\
\multicolumn{7}{l}{\fontsize{7.5}{9}\selectfont Q4\_0 \textperiodcentered{} Converted GGUF} \\
\bottomrule\end{tabular}\par\VNTableNote{Rows are ordered by decoding throughput. Relative throughput uses the mean decoding rate of VoxNexus-MT-0.6B Q4\_0 as the baseline. Bold and underline mark the best and second-best values in each performance column.}
\end{table}\FloatBarrier
On four phones, Q4\_0 averages 99.10 tokens/s, or 7.5\ensuremath{\times} the rate of Hy-MT3-1.8B Q4\_0 (13.23 tokens/s) and 10.0\ensuremath{\times} that of its official Q4\_K\_M package (9.94 tokens/s). Our 12-layer encoder runs once per input, leaving six decoder layers to run at each generation step. Tokenization and kernel selection also affect throughput.

Full-vocabulary SPT1 averages 118.50 tokens/s and 284.8 MiB peak PSS, compared with 12.04 tokens/s and 583.8 MiB for Hy-MT2-1.8B 1.25-bit. Q4\_0 returns the first token sooner than SPT1 (486.9 vs. 651.5 ms), with similar total request times (1,553.7 vs. 1,561.1 ms).

NLLB-200-Distilled-600M int4 has the shortest first-token and request times (263.0 and 1,407.5 ms). Its outputs average 56.9 tokens, compared with 88.6 for Q4\_0. We observed sentence omissions on multi-sentence inputs. Both output completeness and tokenization affect request latency.

\paragraph{Runtime and vocabulary optimization.}
For Q4\_0, the engine selects CPU kernels suited to the available ARM instructions, including integer dot-product kernels for supported 32-bit processors. After copying the tied output matrix into a padded layout, the engine releases the original mapped pages to reduce resident memory. SPT1 uses lookup tables for low-bit decoding and vectorized operations for prefill and output projection.

Vocabulary shortlists reduce the cost of scoring output tokens \citep{ref38}. For SPT1, the target language tag selects 50,000 candidates for all decoding steps. The input vocabulary retains all 128,219 tokens.

\paragraph{Optimized deployment across devices.}
Table 7(b) compares full-vocabulary Q4\_0 and SPT1 with a separate run of SPT1 using the 50k shortlist. The SPT1 configurations share the same weights, runtime and inputs.

With the shortlist, SPT1 averages 166.90 tokens/s and 237.3 MiB peak PSS across the four phones. This gives 68.4\% higher throughput and 46.4\% lower peak PSS than Q4\_0, with the shortest mean request time of the three configurations (1.298 s).

\begin{table}[!htbp]\centering
\ReportTableCaption{Table 7(b)}{Single-thread inference across six Android phones.}
\fontsize{8.5}{10.5}\selectfont\setlength{\tabcolsep}{4.8pt}
\begin{tabular}{@{}llrrrrr@{}}\toprule
Device & Configuration & Decode & Relative & First token & Request & Peak PSS \\
 & & tok/s $\uparrow$ & throughput $\uparrow$ & s $\downarrow$ & s $\downarrow$ & MiB $\downarrow$ \\ \midrule
Four-phone mean & Q4\_0 / full & 99.10 & 1.000\ensuremath{\times} & \textbf{0.487} & 1.554 & 443.0 \\
 & SPT1 / full & 118.50 & 1.196\ensuremath{\times} & 0.652 & 1.561 & 284.8 \\
 & SPT1 / 50k & \textbf{166.90} & \textbf{1.684\ensuremath{\times}} & 0.641 & \textbf{1.298} & \textbf{237.3} \\
\midrule
moto g05 & Q4\_0 / full & 28.87 & 1.000\ensuremath{\times} & \textbf{2.731} & \textbf{5.887} & 449.0 \\
 & SPT1 / full & 18.82 & 0.652\ensuremath{\times} & 2.805 & 7.749 & 271.4 \\
 & SPT1 / 50k & \textbf{29.09} & \textbf{1.008\ensuremath{\times}} & 2.774 & 6.002 & \textbf{225.7} \\
\midrule
TECNO POP 7 & Q4\_0 / full & \textbf{10.97} & \textbf{1.000\ensuremath{\times}} & \textbf{5.232} & \textbf{13.804} & 416.9 \\
 & SPT1 / full & 7.14 & 0.651\ensuremath{\times} & 11.582 & 25.087 & 242.6 \\
 & SPT1 / 50k & 10.19 & 0.929\ensuremath{\times} & 11.564 & 21.330 & \textbf{197.6} \\
\bottomrule\end{tabular}
\par\VNTableNote{Full and 50k refer to output candidate sets of 128,219 and 50,000 tokens. The input vocabulary is unchanged. Each group uses its own Q4\_0 baseline. Bold marks the best results per group. Tables C1--C3 give per-device results.}
\end{table}\FloatBarrier

On the moto g05, shortlisted SPT1 and Q4\_0 decode at similar rates (29.09 and 28.87 tokens/s). On the 32-bit TECNO POP 7, Q4\_0 leads at 10.97 tokens/s, 5.5\ensuremath{\times} the rate of the fastest competing model to complete all six inputs, PLaMo-3-Translate-0.8B Q4\_0 (2.00 tokens/s). Shortlisted SPT1 reaches 10.19 tokens/s with less than half the peak PSS of Q4\_0 (197.6 vs. 416.9 MiB).

\paragraph{Translation quality with vocabulary shortlisting.}
A shortlist can exclude a valid translation. To measure this cost, we decode the C32 benchmarks on GPU using the SPT1 checkpoint from Table 6(a), with and without the same target-language lists.

\begin{table}[!htbp]\centering
\ReportTableCaption{Table 7(c)}{SPT1 translation quality with full and shortlisted output vocabularies on C32.}
\fontsize{8.5}{10.5}\selectfont\setlength{\tabcolsep}{6pt}
\begin{tabular}{@{}lrrr@{\hspace{15pt}}rrr@{}}\toprule
\multicolumn{1}{l}{\textbf{C32 quality}} & \multicolumn{3}{c}{\textbf{WMT24++ (27)}} & \multicolumn{3}{c}{\textbf{FLORES (992)}} \\ \cmidrule(lr){2-4}\cmidrule(lr){5-7}
 & Full & 50k & $\Delta$ & Full & 50k & $\Delta$ \\ \midrule
spBLEU $\uparrow$ & 28.426 & 28.316 & $-0.110$ & 25.187 & 25.164 & $-0.023$ \\
chrF++ $\uparrow$ & 47.077 & 47.013 & $-0.063$ & 43.665 & 43.658 & $-0.007$ \\
COMETKiwi-XXL $\uparrow$ & 78.213 & 78.137 & $-0.077$ & 74.399 & 74.365 & $-0.034$ \\
XCOMET-XXL (ref.) $\uparrow$ & 82.050 & 81.879 & $-0.171$ & 82.520 & 82.475 & $-0.045$ \\
XCOMET-XXL (QE) $\uparrow$ & 85.124 & 84.935 & $-0.189$ & 75.577 & 75.524 & $-0.053$ \\
MetricX-24-XL $\downarrow$ & 3.563 & 3.575 & $+0.012$ & 3.149 & 3.157 & $+0.008$ \\
\bottomrule\end{tabular}
\par\VNTableNote{$\Delta$ is 50k minus full before rounding. Parentheses give direction counts.}
\end{table}\FloatBarrier

The shortlist changes 1.94\% of FLORES translations and 4.52\% of WMT24++ translations. All six metrics decline slightly on both benchmarks (Table 7(c)). The largest drop among the three COMET scores is 0.053 points on FLORES and 0.189 on WMT24++.

\FloatBarrier\Needspace{5\baselineskip}\section{Analysis}
\FloatBarrier\Needspace{5\baselineskip}\subsection{Chinese Enhancement and Complementary Supervised Update Transfer}
We vary the weight \ensuremath{\lambda} of the HQ-SFT update in Equation~\eqref{eq:supervised-transfer} to measure its effect on translation quality across all directions and on the English and Simplified Chinese subsets. Table 8 and Figure 6 compare development-stage checkpoints. Section 4 reports the final model evaluations.

Before HQ-SFT, the continuation anchor scores 76.3059 on the 62-direction Simplified Chinese bidirectional subset, below Hy-MT2-1.8B's 77.7429, while its English bidirectional score is already higher (86.4175 versus 85.5323). HQ-SFT raises Chinese bidirectional COMETKiwi-XXL to 78.7304. Chinese-to-other directions improve from 75.5522 to 79.4289, and other-to-Chinese directions improve from 77.0596 to 78.0320, motivating transfer of this targeted update to the GRPO branch.

\begin{table}[!htbp]
\centering
\ReportTableCaption{Table 8}{COMETKiwi-XXL (\ensuremath{\times}100) across development-stage composition coefficients.}
\small\setlength{\tabcolsep}{5pt}\renewcommand{\arraystretch}{1.15}
\begin{tabular}{@{}lrrrr@{}}\toprule
\textbf{Coefficient} $\lambda$ & \textbf{Full (1,056)} & \textbf{All (992)} & \textbf{English} & \textbf{Simplified Chinese} \\ \midrule
0 & 74.9685 & 74.9177 & 86.6722 & 78.1636 \\
0.25 & 75.0166 & 74.9597 & 86.6931 & 78.4527 \\
0.5 & 75.0625 & 74.9967 & \textbf{86.7130} & 78.8576 \\
0.75 & \textbf{75.0788} & \textbf{75.0049} & 86.7049 & 79.0578 \\
1.0 & 75.0609 & 74.9827 & 86.6652 & \textbf{79.0917} \\
\bottomrule\end{tabular}\par\VNTableNote{Only the full set includes Traditional Chinese. The English and Simplified Chinese columns cover 62 directions each.}
\end{table}

\begin{figure}[!htbp]\centering
\includegraphics[width=.70\linewidth]{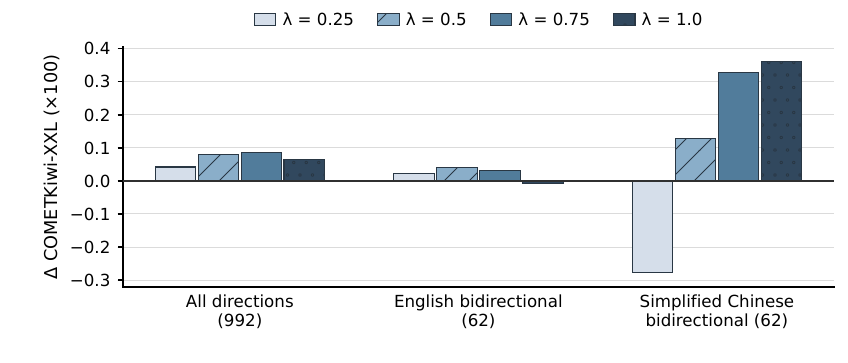}
\caption{Development-stage composition gains over the stronger source branch, max(GRPO, HQ-SFT), in each scope. All scopes exclude Traditional Chinese; values are direction-macro point estimates.}\end{figure}

\FloatBarrier\textbf{Effect of the coefficient.} At \ensuremath{\lambda} = 0.5 and 0.75, the composed model exceeds both GRPO and HQ-SFT on all three aggregates in Figure 6. Across the five coefficients, \ensuremath{\lambda} = 0.75 gives the highest FLORES mean on both the full 1,056 directions and the 992-direction subset. English bidirectional quality peaks at 0.5. Increasing \ensuremath{\lambda} from 0.75 to 1.0 yields a further 0.0339 points on Simplified Chinese at a cost of 0.0180 points overall.

We estimate uncertainty by jointly resampling shared FLORES content IDs across directions in 10,000 paired bootstrap replicates \citep{ref28}. Moving from 0.5 to 0.75 gains 0.0164 points overall (95\% CI, 0.0076 to 0.0253) and 0.2001 points on Simplified Chinese (0.1486 to 0.2529). On the 992-direction subset, the gain is 0.0082 points (\ensuremath{-}0.0008 to 0.0173).

\FloatBarrier\Needspace{5\baselineskip}\subsection{Reward Optimization versus Offline Distillation and Preference Learning}
The offline distillation baseline pairs translations generated by an internal 4B teacher with lower-quality student outputs for the same source. Quality thresholds and a minimum score gap select teacher translations as chosen responses and student outputs as rejected responses.

The training objective combines cross-entropy on the chosen translation with a DPO preference term (CE + 0.2\ensuremath{\times}DPO). Cross-entropy distills the stronger sequence directly \citep{ref16}. DPO encourages the student to prefer the chosen translation over the rejected one relative to a reference policy \citep{ref4}. GRPO instead obtains its relative signal from groups of current-policy samples.

Figure 7 compares GRPO and distilled CE+DPO checkpoints using reference-based MetricX-24-XL on 32 development examples per direction (33.8K translations per checkpoint). The score falls from 2.7800 for the initial supervised model to 2.5686 after 3,500 GRPO updates. An existing distilled CE+DPO recipe reaches 2.6400 after 2,000 updates. Both trajectories share the initial model and development examples, but their data construction, learning rates, and compute differ.

\begin{figure}[!htbp]\centering
\includegraphics[width=.70\linewidth]{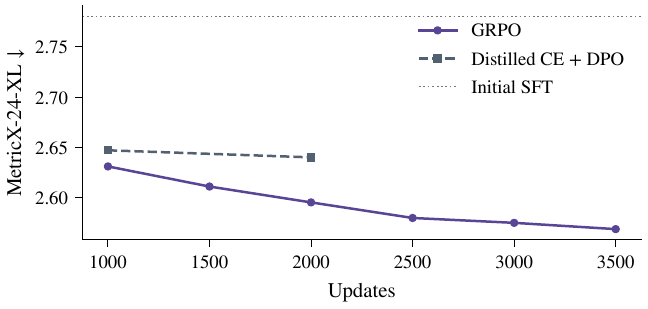}
\caption{MetricX-24-XL-ref on 33.8K development translations; lower is better. GRPO points belong to one training run. CE+DPO points describe the existing comparison recipe.}\end{figure}

\FloatBarrier\Needspace{5\baselineskip}\section{Conclusion}
The 631M encoder--decoder combines structural compression, multilingual recovery and direct non-English supervision with complementary supervised and reward-based updates. On matched FLORES and WMT24++ directions, it outperforms the evaluated compact baselines on aggregate neural metrics. Quantization-aware training preserves near-BF16 quality in Q4\_0 and makes a 160 MiB SPT1 model practical with 1.016-bit MLP weights.

Structural compression also changes the storage tradeoff. Our open-weight Q4\_0 model fits in less space than the 1.25-bit Hy-MT2-1.8B package and achieves the fastest decoding among models that completed all six inputs on the 32-bit device. SPT1 cuts the package size by a further 54\%. With a target-language shortlist, it also delivers the highest mean throughput on the four mainstream phones. The preferred configuration depends on the target processor and the available memory.

\FloatBarrier\ReportReferences{references}
\ReportAppendices
\numberwithin{equation}{section}
\renewcommand{\theHequation}{\theHsection.\arabic{equation}}
\FloatBarrier\section{Languages and Evaluation Coverage}
All 33 entries below are supported by the model. Entries are arranged approximately by total speaker population (first- and second-language users), with the two Chinese script variants kept together. The ordering follows approximate \href{https://en.wikipedia.org/wiki/List_of_languages_by_total_number_of_speakers}{speaker-population estimates}. This ordering does not affect evaluation weights. Check marks indicate membership in each shared evaluation set used in Table 4. Traditional Chinese is included in the full 1,056-direction evaluation but excluded from these shared sets. C28-M and C28-P contain different language memberships despite their equal size.

\begin{table}[!htbp]
\centering
\small\setlength{\tabcolsep}{4pt}\renewcommand{\arraystretch}{1.15}
\begin{tabular}{@{}l l c c c c c@{}}\toprule
\textbf{Language / script variant} & \textbf{FLORES code} & \textbf{C15} & \textbf{C27} & \textbf{C28-M} & \textbf{C28-P} & \textbf{C32} \\ \midrule
English & \texttt{eng\_Latn} & \checkmark & \checkmark & \checkmark & \checkmark & \checkmark \\
Chinese (Simplified) & \texttt{zho\_Hans} & \checkmark & \checkmark & \checkmark & \checkmark & \checkmark \\
Chinese (Traditional) & \texttt{zho\_Hant} & --- & --- & --- & --- & --- \\
Hindi & \texttt{hin\_Deva} & \checkmark & \checkmark & \checkmark & \checkmark & \checkmark \\
Spanish & \texttt{spa\_Latn} & \checkmark & \checkmark & \checkmark & \checkmark & \checkmark \\
Modern Standard Arabic & \texttt{arb\_Arab} & --- & \checkmark & \checkmark & \checkmark & \checkmark \\
French & \texttt{fra\_Latn} & \checkmark & \checkmark & \checkmark & \checkmark & \checkmark \\
Bengali & \texttt{ben\_Beng} & --- & \checkmark & \checkmark & \checkmark & \checkmark \\
Portuguese & \texttt{por\_Latn} & \checkmark & \checkmark & \checkmark & --- & \checkmark \\
Indonesian & \texttt{ind\_Latn} & --- & \checkmark & \checkmark & \checkmark & \checkmark \\
Urdu & \texttt{urd\_Arab} & --- & \checkmark & \checkmark & \checkmark & \checkmark \\
Russian & \texttt{rus\_Cyrl} & \checkmark & \checkmark & \checkmark & \checkmark & \checkmark \\
German & \texttt{deu\_Latn} & \checkmark & \checkmark & \checkmark & \checkmark & \checkmark \\
Japanese & \texttt{jpn\_Jpan} & \checkmark & \checkmark & \checkmark & \checkmark & \checkmark \\
Marathi & \texttt{mar\_Deva} & --- & --- & --- & \checkmark & \checkmark \\
Vietnamese & \texttt{vie\_Latn} & --- & \checkmark & \checkmark & \checkmark & \checkmark \\
Telugu & \texttt{tel\_Telu} & --- & --- & --- & \checkmark & \checkmark \\
Turkish & \texttt{tur\_Latn} & --- & \checkmark & \checkmark & --- & \checkmark \\
Tagalog & \texttt{tgl\_Latn} & --- & \checkmark & \checkmark & \checkmark & \checkmark \\
Tamil & \texttt{tam\_Taml} & --- & --- & \checkmark & \checkmark & \checkmark \\
Western Persian & \texttt{pes\_Arab} & --- & \checkmark & \checkmark & \checkmark & \checkmark \\
Korean & \texttt{kor\_Hang} & \checkmark & \checkmark & \checkmark & \checkmark & \checkmark \\
Thai & \texttt{tha\_Thai} & --- & \checkmark & \checkmark & \checkmark & \checkmark \\
Italian & \texttt{ita\_Latn} & \checkmark & \checkmark & \checkmark & \checkmark & \checkmark \\
Gujarati & \texttt{guj\_Gujr} & --- & --- & --- & \checkmark & \checkmark \\
Polish & \texttt{pol\_Latn} & \checkmark & \checkmark & \checkmark & \checkmark & \checkmark \\
Burmese & \texttt{mya\_Mymr} & --- & \checkmark & \checkmark & \checkmark & \checkmark \\
Ukrainian & \texttt{ukr\_Cyrl} & \checkmark & --- & --- & --- & \checkmark \\
Standard Malay & \texttt{zsm\_Latn} & --- & \checkmark & \checkmark & \checkmark & \checkmark \\
Dutch & \texttt{nld\_Latn} & \checkmark & \checkmark & \checkmark & \checkmark & \checkmark \\
Khmer & \texttt{khm\_Khmr} & --- & \checkmark & \checkmark & \checkmark & \checkmark \\
Czech & \texttt{ces\_Latn} & \checkmark & \checkmark & \checkmark & --- & \checkmark \\
Hebrew & \texttt{heb\_Hebr} & --- & \checkmark & \checkmark & \checkmark & \checkmark \\
\bottomrule\end{tabular}
\end{table}

\FloatBarrier\section{Implemented Reward Objective}
For sampled token t of candidate i, let \ensuremath{\ell_{it}} be the current policy log probability and \ensuremath{\ell_{\mathrm{ref},it}} the frozen reference-policy log probability. The implementation uses the single-update ratio

\begin{equation}\label{eq:policy-ratio}
\rho_{it}=\exp\big(\ell_{it}-\operatorname{stopgrad}(\ell_{it})\big).
\end{equation}
The ratio in Equation~\eqref{eq:policy-ratio} equals one on each forward pass but carries the policy gradient. Clipping is therefore inactive in this single-update setting. We retain the clipped form with \(\epsilon=0.2\) to show the implemented loss. Here \(A_i\) is the group-relative advantage defined in Equation~\eqref{eq:group-advantage}. The reference term uses \ensuremath{d_{it}}=\ensuremath{\ell_{\mathrm{ref},it}}\ensuremath{-}\ensuremath{\ell_{it}} and the estimator exp(\ensuremath{d_{it}})\ensuremath{-}\ensuremath{d_{it}}\ensuremath{-}1, multiplied by \ensuremath{\rho_{it}} in the implemented bias-correction path.

\Needspace{6\baselineskip}With token mask \ensuremath{m_{it}}, the distributed loss is
\begin{equation}\label{eq:training-objective}
\begin{aligned}
\mathcal{L}(\theta)&=\frac{1}{\sum_{i,t}m_{it}}\sum_{i,t}m_{it}\left[\ell^{\mathrm{policy}}_{it}+\beta\rho_{it}(e^{d_{it}}-d_{it}-1)\right],\quad \beta=0.02,\\
\ell^{\mathrm{policy}}_{it}&=-\min\!\left(\rho_{it}A_i,\operatorname{clip}(\rho_{it},1-\epsilon,1+\epsilon)A_i\right).
\end{aligned}
\end{equation}
The denominator is summed across all policy workers. Padding and entire completions that fail to reach EOS before the generation cap are excluded by the mask. Eligible completion lengths include EOS. Groups with zero policy advantages can still contribute to the denominator and the KL term. This implements DAPO-style token-level reduction with our reference-policy regularizer and group-eligibility rules \citep{ref32}.

GRPO uses AdamW with \ensuremath{\beta_1}=0.9, \ensuremath{\beta_2}=0.999, \ensuremath{\epsilon}=\ensuremath{10^{-8}}, weight decay 0.01, and gradient-norm cap 1.0. Its learning rate is 5\ensuremath{\times}\ensuremath{10^{-7}}. Source and completion limits are 512 tokens; the reference input limit in the reward configuration is 256. The final recipe specifies four policy workers, which is distinct from eight-way supervised data parallelism.

\FloatBarrier\section{Mobile Deployment Measurements}
Measurements span multiple sessions using the same device models, FLORES-200 inputs and single-thread protocol. We use one core for prefill and decoding (CPU7 on Galaxy S24 and Pixel 10, CPU4 on Galaxy Z Flip4 and TECNO POP 7, CPU6 on Galaxy A34 and moto g05). We translate three FLORES passages in both directions between English and Simplified Chinese. The short, medium and long passages contain 10, 40 and 120 English words in one, two and five sentences. Each input has two warmups and six timed repetitions with greedy decoding and a 512-token limit. Speed and memory use separate processes.

For each input we take the median of six timed calls, averaging these medians across sessions when an input is repeated. We then average over inputs, giving each phone equal weight in the four-phone mean. Request time excludes model loading. Relative throughput divides the mean decoding rate by that of VoxNexus-MT-0.6B Q4\_0 on the same completed inputs before rounding.

The 14--15 December 2026 measurements cover all Table 7(a) models. Conventional GGUF models share voxnexus-mt.cpp v0.1.3 (356d5e133). The 50k SPT1 results come from 13 December. All runs use the same six inputs. The request timeout was 900 s per test in the full rerun.

\paragraph{Six-phone evaluation.}
Table 7(b) extends the comparison to the moto g05 (Helio G81 Extreme, 4 GB, 64-bit Android 15) and TECNO POP 7 (SC9863A, 2 GB, 32-bit Android 12). On the TECNO POP 7, a speed failure precluded a memory run for that input. Speed and memory coverage can therefore differ.

Peak PSS is the largest of the six per-input memory estimates on each phone. We average those peaks across the four phones in Table 7(a). Table C3 gives the individual VoxNexus results.

\begin{table}[!htbp]\centering
\ReportTableCaption{Table C1}{Single-thread inference on moto g05 (4 GB, 64-bit).}
\fontsize{8.5}{10.5}\selectfont\setlength{\tabcolsep}{4.8pt}
\begin{tabular}{@{}lrrrrr@{}}\toprule
Model / configuration & Decode & Relative & First token & Request & Peak PSS \\
 & tok/s $\uparrow$ & throughput $\uparrow$ & s $\downarrow$ & s $\downarrow$ & MiB $\downarrow$ \\ \midrule
VoxNexus-MT-0.6B SPT1 / 50k & \textbf{29.09} & \textbf{1.008\ensuremath{\times}} & 2.77 & 6.00 & \textbf{225.7} \\
VoxNexus-MT-0.6B Q4\_0 / full & \underline{28.87} & \underline{1.000\ensuremath{\times}} & \underline{2.73} & \underline{5.89} & 449.0 \\
VoxNexus-MT-0.6B SPT1 / full & 18.82 & 0.652\ensuremath{\times} & 2.80 & 7.75 & \underline{271.4} \\
NLLB-200-Distilled-600M int4 & 14.81 & 0.513\ensuremath{\times} & \textbf{1.63} & \textbf{5.79} & 934.1 \\
MiLMMT-46-1B-v1.0 Q4\_0 & 7.84 & 0.272\ensuremath{\times} & 6.08 & 17.15 & 803.4 \\
NLLB-200-1.3B int4 & 7.60 & 0.263\ensuremath{\times} & 4.71 & 15.33 & 1,516.6 \\
PLaMo-3-Translate-0.8B Q4\_0 & 7.12 & 0.247\ensuremath{\times} & 5.39 & 18.95 & 661.8 \\
Gemma-3-1B-IT QAT Q4\_0 & 3.87 & 0.134\ensuremath{\times} & 6.69 & 29.35 & 1,061.9 \\
Hy-MT2-1.8B Q4\_0 & 3.79 & 0.131\ensuremath{\times} & 12.72 & 34.10 & 1,127.0 \\
Hy-MT2-1.8B 1.25bit & 2.93 & 0.102\ensuremath{\times} & 22.84 & 50.59 & 580.0 \\
Hy-MT3-1.8B Q4\_0 & 2.87 & 0.100\ensuremath{\times} & 14.05 & 41.66 & 1,130.5 \\
Hy-MT3-1.8B Q4\_K\_M & 2.54 & 0.088\ensuremath{\times} & 16.71 & 48.23 & 1,383.0 \\
Index-Translate-2B Q4\_0 & 2.52 & 0.087\ensuremath{\times} & 13.75 & 45.48 & 1,240.8 \\
Qwen3.5-2B Q4\_0 & 2.52 & 0.087\ensuremath{\times} & 13.38 & 46.59 & 1,239.2 \\
PLaMo-3-Translate-2B Q4\_0 & 2.31 & 0.080\ensuremath{\times} & 21.92 & 64.18 & 1,577.8 \\
GemmaX2-28-2B-v0.2 Q4\_0 & 1.89 & 0.066\ensuremath{\times} & 16.29 & 62.52 & 1,703.2 \\
Tower-Plus-2B Q4\_0 & 1.87 & 0.065\ensuremath{\times} & 18.21 & 62.42 & 1,705.2 \\
\bottomrule\end{tabular}
\par\VNTableNote{All configurations completed all six inputs. Bold and underline indicate the best and second-best results.}
\end{table}\FloatBarrier

\begin{table}[!htbp]\centering
\ReportTableCaption{Table C2}{Single-thread inference on TECNO POP 7 (2 GB, 32-bit).}
\fontsize{8.5}{10.5}\selectfont\setlength{\tabcolsep}{3.7pt}
\begin{tabular}{@{}lrrrrrrr@{}}\toprule
Model / configuration & Decode & Relative & Short & Medium & Long & Mean & Done \\
 & tok/s $\uparrow$ & throughput $\uparrow$ & s $\downarrow$ & s $\downarrow$ & s $\downarrow$ & s $\downarrow$ &  \\ \midrule
VoxNexus-MT-0.6B Q4\_0 / full & \textbf{10.97} & \textbf{1.000\ensuremath{\times}} & \textbf{3.17} & \textbf{8.23} & \textbf{30.01} & \textbf{13.80} & 6/6 \\
VoxNexus-MT-0.6B SPT1 / 50k & \underline{10.19} & \underline{0.929\ensuremath{\times}} & \underline{4.73} & \underline{12.41} & \underline{46.85} & \underline{21.33} & 6/6 \\
VoxNexus-MT-0.6B SPT1 / full & 7.14 & 0.651\ensuremath{\times} & 5.63 & 14.74 & 54.90 & 25.09 & 6/6 \\
PLaMo-3-Translate-0.8B Q4\_0 & 2.00 & 0.182\ensuremath{\times} & 13.62 & 35.04 & 131.31 & 59.99 & 6/6 \\
MiLMMT-46-1B-v1.0 Q4\_0 & 1.90 & 0.173\ensuremath{\times} & 14.49 & 33.29 & 121.10 & 56.29 & 6/6 \\
Hy-MT2-1.8B Q4\_0 & 1.03 & 0.094\ensuremath{\times} & 27.20 & 68.55 & 215.90 & 103.88 & 6/6 \\
Hy-MT3-1.8B Q4\_0 & 1.01 & 0.092\ensuremath{\times} & 27.13 & 67.28 & 223.81 & 106.08 & 6/6 \\
Gemma-3-1B-IT QAT Q4\_0 & 0.54 & 0.050\ensuremath{\times} & 44.54 & 98.57 & 352.42 & 165.18 & 6/6 \\
Qwen3.5-2B Q4\_0 & 0.29 & 0.026\ensuremath{\times} & 90.14 & 183.85 & 687.44 & 320.48 & 6/6 \\
Index-Translate-2B Q4\_0 & 0.29 & 0.026\ensuremath{\times} & 80.66 & 185.15 & 687.92 & 317.91 & 6/6 \\
\midrule
Hy-MT3-1.8B Q4\_K\_M & 0.12 & 0.010\ensuremath{\times} & 204.53 & 511.44 & --- & --- & 4/6 \\
\midrule
PLaMo-3-Translate-2B Q4\_0 & 0.03 & 0.003\ensuremath{\times} & --- & --- & --- & --- & 1/6 \\
\midrule
GemmaX2-28-2B-v0.2 Q4\_0 & --- & --- & --- & --- & --- & --- & 0/6 \\
NLLB-200-1.3B int4 & --- & --- & --- & --- & --- & --- & 0/6 \\
NLLB-200-Distilled-600M int4 & --- & --- & --- & --- & --- & --- & 0/6 \\
Tower-Plus-2B Q4\_0 & --- & --- & --- & --- & --- & --- & 0/6 \\
\bottomrule\end{tabular}
\par\VNTableNote{Each length requires both directions. Mean latency and ranking require all six speed tests. A dash indicates insufficient results after a timeout (900 s), memory allocation failure or decoding error.}
\end{table}\FloatBarrier

Ten configurations in Table C2 completed all six inputs on the TECNO POP 7, including SPT1 with a 50k shortlist. Hy-MT3-1.8B Q4\_0 completed all six, while Q4\_K\_M failed on both long inputs. Hy-MT2-1.8B 1.25-bit requires AArch64 and could not run on 32-bit Android.

\paragraph{Relevance to IoT devices.}
The TECNO POP 7 runs SPT1 with the 50k shortlist on one Cortex-A55 core of its \href{https://www.unisoc.com/en/product/SmartPhone/9863A}{UNISOC SC9863A} with 197.6~MiB peak PSS. Short and long requests average 4.73 s and 46.85 s. On the same device, Q4\_0 reduces these times to 3.17 s and 30.01 s at 416.9~MiB peak PSS. The 2 GB \href{https://dl.radxa.com/zero3/docs/hw/3w/radxa_zero_3w_product_brief.pdf}{Radxa ZERO 3W} matches the phone's CPU core type, maximum clock rate (1.6 GHz) and RAM capacity. The \href{https://www.raspberrypi.com/products/compute-module-4/}{Raspberry Pi Compute Module 4} also offers a 2 GB configuration, with Cortex-A72 cores at 1.5 GHz. The phone measurements support the feasibility of local translation on IoT and embedded platforms with similar resources. Actual latency on either board depends on memory bandwidth, thermal limits and runtime support.

\begin{table}[!htbp]\centering
\ReportTableCaption{Table C3}{Per-device breakdown of the four-phone mean in Table 7(b).}
\fontsize{8.5}{10.5}\selectfont\setlength{\tabcolsep}{4pt}
\begin{tabular}{@{}lrrrrrrrr@{}}\toprule
 & \multicolumn{4}{c}{Decode (tok/s)} & \multicolumn{2}{c}{Request (s)} & \multicolumn{2}{c}{Peak PSS (MiB)} \\
\cmidrule(lr){2-5}\cmidrule(lr){6-7}\cmidrule(lr){8-9}
Phone & Q4\_0 Full & SPT1 Full & SPT1 50k & Gain & SPT1 Full & SPT1 50k & SPT1 Full & SPT1 50k \\ \midrule
Galaxy S24 & 138.01 & 167.86 & 236.41 & +40.8\% & 0.971 & 0.801 & 292.5 & 245.6 \\
Pixel 10 & 131.71 & 154.15 & 219.59 & +42.5\% & 0.972 & 0.770 & 279.7 & 234.3 \\
Galaxy Z Flip4 & 61.68 & 84.90 & 116.57 & +37.3\% & 1.841 & 1.551 & 290.3 & 243.9 \\
Galaxy A34 & 65.00 & 67.08 & 95.05 & +41.7\% & 2.461 & 2.069 & 276.9 & 225.4 \\
\bottomrule\end{tabular}
\par\VNTableNote{Gain is the percentage difference in mean SPT1 decoding rate between the 50k and full configurations, relative to full.}
\end{table}\FloatBarrier

\paragraph{Shortlist quality.}
Table 7(c) uses greedy decoding with the full input vocabulary in both conditions. On C32, the shortlist changes 19,489 of 1,003,904 FLORES translations and 1,172 of 25,920 WMT24++ translations. A paired bootstrap analysis with 10,000 resamples of aligned FLORES segments or WMT24++ source documents shows small but statistically significant declines across all four neural metrics on both benchmarks.

\clearpage\section{English and Chinese Subgroup Results}
\setlength{\intextsep}{12pt}\setlength{\textfloatsep}{12pt}\setlength{\floatsep}{16pt}
English and Chinese denote bidirectional groups involving English and Simplified Chinese, respectively. Traditional Chinese is excluded. Table D1 follows Table 4; Tables D2--D3 use the score/\ensuremath{\Delta} layout and highlighting defined in Section 4.4.

\begingroup
\fontsize{9}{11}\selectfont\setlength{\tabcolsep}{2.1pt}\renewcommand{\arraystretch}{1.15}
\setlength{\LTpre}{5pt}\setlength{\LTpost}{0pt}
\begin{longtable}{@{}lrrrrrr@{\hspace{8pt}}rrrrrr@{}}
\multicolumn{13}{@{}l@{}}{\makebox[0pt][l]{\parbox{\linewidth}{\ReportTableCaption{Table D1}{English and Simplified Chinese bidirectional scores corresponding to Table 4.}}}}\\[6pt]
\toprule
\multicolumn{1}{l}{Model} & \multicolumn{6}{c}{FLORES EN \ensuremath{\leftrightarrow} others} & \multicolumn{6}{c}{FLORES ZH \ensuremath{\leftrightarrow} others} \\
\cmidrule(lr){2-7}\cmidrule(lr){8-13}
 & spB $\uparrow$ & chrF $\uparrow$ & CK $\uparrow$ & XC-r $\uparrow$ & XC-q $\uparrow$ & MX $\downarrow$ & spB $\uparrow$ & chrF $\uparrow$ & CK $\uparrow$ & XC-r $\uparrow$ & XC-q $\uparrow$ & MX $\downarrow$ \\ \midrule
\endfirsthead
\multicolumn{13}{@{}l}{\textbf{Table D1} (continued)}\\[3pt]
\toprule
\multicolumn{1}{l}{Model} & \multicolumn{6}{c}{FLORES EN \ensuremath{\leftrightarrow} others} & \multicolumn{6}{c}{FLORES ZH \ensuremath{\leftrightarrow} others} \\
\cmidrule(lr){2-7}\cmidrule(lr){8-13}
 & spB $\uparrow$ & chrF $\uparrow$ & CK $\uparrow$ & XC-r $\uparrow$ & XC-q $\uparrow$ & MX $\downarrow$ & spB $\uparrow$ & chrF $\uparrow$ & CK $\uparrow$ & XC-r $\uparrow$ & XC-q $\uparrow$ & MX $\downarrow$ \\ \midrule
\endhead
\midrule\endfoot
\bottomrule\endlastfoot
\multicolumn{1}{l}{\textbf{C15 \textperiodcentered{} 15 languages}} & \multicolumn{6}{c}{\textbf{28 directions}} & \multicolumn{6}{c}{\textbf{28 directions}} \\*
Tower-Plus-2B & \textbf{39.11} & \textbf{56.98} & \underline{88.07} & \underline{93.45} & \underline{94.37} & \underline{2.384} & \underline{25.54} & \textbf{34.29} & \underline{77.83} & \underline{86.26} & \underline{79.32} & \underline{2.447} \\*
VoxNexus-MT-0.6B BF16 & \underline{36.29} & \underline{55.21} & \textbf{88.58} & \textbf{94.35} & \textbf{95.29} & \textbf{2.334} & \textbf{26.16} & \underline{32.75} & \textbf{80.41} & \textbf{89.97} & \textbf{83.66} & \textbf{2.184} \\
\addlinespace[3pt]
\multicolumn{1}{l}{\textbf{C27 \textperiodcentered{} 27 languages}} & \multicolumn{6}{c}{\textbf{52 directions}} & \multicolumn{6}{c}{\textbf{52 directions}} \\*
GemmaX2-28-2B-v0.2 & \textbf{39.99} & \textbf{57.75} & \underline{88.10} & \underline{91.68} & \underline{92.48} & \underline{2.383} & \textbf{27.49} & \textbf{34.51} & \underline{78.93} & \underline{85.47} & \underline{77.44} & \underline{2.481} \\*
VoxNexus-MT-0.6B BF16 & \underline{34.80} & \underline{54.78} & \textbf{88.21} & \textbf{92.43} & \textbf{93.19} & \textbf{2.364} & \underline{25.51} & \underline{32.41} & \textbf{80.41} & \textbf{87.87} & \textbf{80.39} & \textbf{2.282} \\
\addlinespace[3pt]
\multicolumn{1}{l}{\textbf{C28-M \textperiodcentered{} 28 languages}} & \multicolumn{6}{c}{\textbf{54 directions}} & \multicolumn{6}{c}{\textbf{54 directions}} \\*
MiLMMT-46-1B-v1.0 & \textbf{35.62} & \textbf{55.10} & \underline{86.27} & \underline{89.00} & \underline{90.32} & \underline{2.709} & \underline{23.30} & \underline{31.75} & \underline{76.82} & \underline{81.18} & \underline{74.89} & \underline{2.846} \\*
VoxNexus-MT-0.6B BF16 & \underline{34.52} & \underline{54.60} & \textbf{87.91} & \textbf{92.18} & \textbf{92.97} & \textbf{2.384} & \textbf{25.40} & \textbf{32.34} & \textbf{80.12} & \textbf{87.58} & \textbf{79.98} & \textbf{2.305} \\
\addlinespace[3pt]
\multicolumn{1}{l}{\textbf{C28-P \textperiodcentered{} 28 languages}} & \multicolumn{6}{c}{\textbf{54 directions}} & \multicolumn{6}{c}{\textbf{54 directions}} \\*
PLaMo-3-Translate-0.8B & \underline{35.37} & \underline{54.09} & 83.62 & 86.17 & 87.46 & 3.143 & 23.37 & 31.63 & 73.86 & 78.27 & 72.46 & 3.302 \\*
PLaMo-3-Translate-2B & \textbf{37.56} & \textbf{55.73} & \underline{86.09} & \underline{89.85} & \underline{90.74} & \underline{2.598} & \textbf{25.85} & \textbf{33.42} & \underline{77.60} & \underline{83.68} & \underline{76.44} & \underline{2.689} \\*
VoxNexus-MT-0.6B BF16 & 33.46 & 53.64 & \textbf{86.29} & \textbf{91.68} & \textbf{92.48} & \textbf{2.412} & \underline{25.02} & \underline{31.86} & \textbf{78.83} & \textbf{87.03} & \textbf{79.23} & \textbf{2.357} \\
\addlinespace[3pt]
\multicolumn{1}{l}{\textbf{C32 \textperiodcentered{} 32 languages}} & \multicolumn{6}{c}{\textbf{62 directions}} & \multicolumn{6}{c}{\textbf{62 directions}} \\*
NLLB-200-Distilled-600M & 33.26 & 52.64 & 78.04 & 81.44 & 82.77 & 4.014 & 15.65 & 25.19 & 56.12 & 60.82 & 54.84 & 6.144 \\*
NLLB-200-1.3B & \textbf{36.03} & \underline{54.59} & 80.64 & 84.43 & 85.45 & 3.479 & 18.37 & 27.17 & 61.52 & 66.17 & 59.30 & 5.280 \\*
Gemma-3-1B-IT & 23.49 & 43.92 & 69.01 & 68.76 & 70.78 & 5.739 & 11.26 & 19.79 & 56.92 & 57.28 & 56.78 & 6.017 \\*
Qwen3.5-2B & 22.86 & 43.67 & 69.04 & 67.55 & 69.08 & 5.894 & 15.71 & 25.54 & 59.92 & 60.96 & 55.98 & 5.370 \\*
TranslateGemma-4B & 30.86 & 51.75 & 84.54 & 87.65 & 88.22 & 2.823 & 21.71 & 30.65 & 76.06 & 80.96 & 73.20 & 2.940 \\*
Index-Translate-2B BF16 & 35.04 & 54.39 & 84.79 & 87.53 & 88.90 & 3.045 & 23.99 & \textbf{32.18} & 76.65 & 81.69 & 74.70 & 2.973 \\*
Hy-MT2-1.8B BF16 & 32.94 & 53.09 & 85.53 & \underline{89.85} & \underline{90.97} & \underline{2.722} & 23.48 & 31.70 & \underline{77.74} & \underline{84.11} & \underline{77.60} & \underline{2.733} \\*
Hy-MT3-1.8B BF16 & \underline{35.78} & \textbf{55.23} & \underline{85.72} & 89.37 & 90.64 & 2.733 & \underline{24.04} & 31.86 & 77.56 & 83.04 & 76.53 & 2.781 \\*
VoxNexus-MT-0.6B BF16 & 34.37 & 54.53 & \textbf{86.79} & \textbf{91.96} & \textbf{92.73} & \textbf{2.450} & \textbf{25.20} & \underline{32.10} & \textbf{79.20} & \textbf{87.22} & \textbf{79.25} & \textbf{2.401} \\
\end{longtable}
\VNTableNote{Coverage sets, metric order and highlighting follow Table 4.}
\endgroup

\clearpage
\begin{table}[!htbp]\centering
\ReportTableCaption{Table D2}{C32 English and Chinese bidirectional results: 62 directions per subgroup.}
\fontsize{9}{11}\selectfont\renewcommand{\arraystretch}{1.08}\setlength{\tabcolsep}{2.1pt}\begin{tabular}{@{}lrrrrrr@{\hspace{8pt}}rrrrrr@{}}\toprule
\textbf{Model / method} & \multicolumn{6}{c}{FLORES EN \ensuremath{\leftrightarrow} others} & \multicolumn{6}{c}{FLORES ZH \ensuremath{\leftrightarrow} others} \\ \cmidrule(lr){2-7}\cmidrule(lr){8-13}
 & spB $\uparrow$ & chrF $\uparrow$ & CK $\uparrow$ & XC-r $\uparrow$ & XC-q $\uparrow$ & MX $\downarrow$ & spB $\uparrow$ & chrF $\uparrow$ & CK $\uparrow$ & XC-r $\uparrow$ & XC-q $\uparrow$ & MX $\downarrow$ \\ \midrule
VoxNexus-MT-0.6B Q4\_0 & \underline{34.31} & \underline{54.50} & \textbf{86.75} & \textbf{91.91} & \textbf{92.65} & \textbf{2.459} & \textbf{26.80} & \textbf{33.14} & \textbf{78.79} & \textbf{86.83} & \textbf{78.27} & \textbf{2.427} \\
{\fontsize{8}{10}\selectfont QAT \textperiodcentered{} \ensuremath{\Delta} BF16} & {\fontsize{8}{10}\selectfont -0.05} & {\fontsize{8}{10}\selectfont -0.03} & {\fontsize{8}{10}\selectfont -0.04} & {\fontsize{8}{10}\selectfont -0.05} & {\fontsize{8}{10}\selectfont -0.08} & {\fontsize{8}{10}\selectfont +0.009} & {\fontsize{8}{10}\selectfont +1.60} & {\fontsize{8}{10}\selectfont +1.03} & {\fontsize{8}{10}\selectfont -0.41} & {\fontsize{8}{10}\selectfont -0.38} & {\fontsize{8}{10}\selectfont -0.98} & {\fontsize{8}{10}\selectfont +0.026} \\
\addlinespace[6pt]
VoxNexus-MT-0.6B SPT1 & 32.97 & 53.54 & \underline{86.12} & \underline{90.91} & \underline{91.86} & \underline{2.622} & \underline{25.24} & \underline{32.30} & \underline{78.40} & \underline{85.58} & \underline{77.90} & \underline{2.566} \\
{\fontsize{8}{10}\selectfont QAT \textperiodcentered{} \ensuremath{\Delta} BF16} & {\fontsize{8}{10}\selectfont -1.40} & {\fontsize{8}{10}\selectfont -0.99} & {\fontsize{8}{10}\selectfont -0.67} & {\fontsize{8}{10}\selectfont -1.06} & {\fontsize{8}{10}\selectfont -0.87} & {\fontsize{8}{10}\selectfont +0.171} & {\fontsize{8}{10}\selectfont +0.04} & {\fontsize{8}{10}\selectfont +0.19} & {\fontsize{8}{10}\selectfont -0.80} & {\fontsize{8}{10}\selectfont -1.64} & {\fontsize{8}{10}\selectfont -1.35} & {\fontsize{8}{10}\selectfont +0.165} \\
\addlinespace[6pt]
Hy-MT2-1.8B 2bit & 33.14 & 53.36 & 84.35 & 88.02 & 89.33 & 2.952 & 22.84 & 31.40 & 76.20 & 81.49 & 75.46 & 2.935 \\
{\fontsize{8}{10}\selectfont QAT \textperiodcentered{} \ensuremath{\Delta} BF16} & {\fontsize{8}{10}\selectfont +0.20} & {\fontsize{8}{10}\selectfont +0.27} & {\fontsize{8}{10}\selectfont -1.18} & {\fontsize{8}{10}\selectfont -1.83} & {\fontsize{8}{10}\selectfont -1.64} & {\fontsize{8}{10}\selectfont +0.231} & {\fontsize{8}{10}\selectfont -0.64} & {\fontsize{8}{10}\selectfont -0.30} & {\fontsize{8}{10}\selectfont -1.54} & {\fontsize{8}{10}\selectfont -2.62} & {\fontsize{8}{10}\selectfont -2.14} & {\fontsize{8}{10}\selectfont +0.202} \\
\addlinespace[6pt]
Hy-MT2-1.8B 1.25bit & 30.67 & 51.87 & 84.21 & 88.76 & 89.84 & 2.886 & 22.45 & 31.09 & 76.61 & 83.08 & 76.82 & 2.786 \\
{\fontsize{8}{10}\selectfont QAT \textperiodcentered{} \ensuremath{\Delta} BF16} & {\fontsize{8}{10}\selectfont -2.27} & {\fontsize{8}{10}\selectfont -1.22} & {\fontsize{8}{10}\selectfont -1.32} & {\fontsize{8}{10}\selectfont -1.09} & {\fontsize{8}{10}\selectfont -1.12} & {\fontsize{8}{10}\selectfont +0.165} & {\fontsize{8}{10}\selectfont -1.03} & {\fontsize{8}{10}\selectfont -0.60} & {\fontsize{8}{10}\selectfont -1.14} & {\fontsize{8}{10}\selectfont -1.03} & {\fontsize{8}{10}\selectfont -0.78} & {\fontsize{8}{10}\selectfont +0.052} \\
\addlinespace[6pt]
Hy-MT3-1.8B Q4\_K\_M & \textbf{35.21} & \textbf{54.86} & 85.40 & 88.87 & 90.25 & 2.806 & 23.62 & 31.58 & 77.28 & 82.47 & 76.17 & 2.843 \\
{\fontsize{8}{10}\selectfont PTQ \textperiodcentered{} \ensuremath{\Delta} BF16} & {\fontsize{8}{10}\selectfont -0.57} & {\fontsize{8}{10}\selectfont -0.37} & {\fontsize{8}{10}\selectfont -0.33} & {\fontsize{8}{10}\selectfont -0.50} & {\fontsize{8}{10}\selectfont -0.39} & {\fontsize{8}{10}\selectfont +0.073} & {\fontsize{8}{10}\selectfont -0.43} & {\fontsize{8}{10}\selectfont -0.28} & {\fontsize{8}{10}\selectfont -0.28} & {\fontsize{8}{10}\selectfont -0.57} & {\fontsize{8}{10}\selectfont -0.36} & {\fontsize{8}{10}\selectfont +0.062} \\
\addlinespace[6pt]
Index-Translate-2B Q4\_K\_S & 32.22 & 51.93 & 82.01 & 82.38 & 83.54 & 3.656 & 22.02 & 30.92 & 73.01 & 76.95 & 71.30 & 3.425 \\
{\fontsize{8}{10}\selectfont PTQ \textperiodcentered{} \ensuremath{\Delta} BF16} & {\fontsize{8}{10}\selectfont -2.82} & {\fontsize{8}{10}\selectfont -2.47} & {\fontsize{8}{10}\selectfont -2.78} & {\fontsize{8}{10}\selectfont -5.15} & {\fontsize{8}{10}\selectfont -5.36} & {\fontsize{8}{10}\selectfont +0.610} & {\fontsize{8}{10}\selectfont -1.98} & {\fontsize{8}{10}\selectfont -1.26} & {\fontsize{8}{10}\selectfont -3.64} & {\fontsize{8}{10}\selectfont -4.74} & {\fontsize{8}{10}\selectfont -3.40} & {\fontsize{8}{10}\selectfont +0.451} \\
\bottomrule\end{tabular}\end{table}

\begin{table}[!htbp]\centering
\ReportTableCaption{Table D3}{C28-P English and Chinese bidirectional results: 54 directions per subgroup.}
\fontsize{9}{11}\selectfont\renewcommand{\arraystretch}{1.08}\setlength{\tabcolsep}{2.1pt}\begin{tabular}{@{}lrrrrrr@{\hspace{8pt}}rrrrrr@{}}\toprule
\textbf{Model / method} & \multicolumn{6}{c}{FLORES EN \ensuremath{\leftrightarrow} others} & \multicolumn{6}{c}{FLORES ZH \ensuremath{\leftrightarrow} others} \\ \cmidrule(lr){2-7}\cmidrule(lr){8-13}
 & spB $\uparrow$ & chrF $\uparrow$ & CK $\uparrow$ & XC-r $\uparrow$ & XC-q $\uparrow$ & MX $\downarrow$ & spB $\uparrow$ & chrF $\uparrow$ & CK $\uparrow$ & XC-r $\uparrow$ & XC-q $\uparrow$ & MX $\downarrow$ \\ \midrule
VoxNexus-MT-0.6B Q4\_0 & 33.36 & 53.58 & \textbf{86.24} & \textbf{91.61} & \textbf{92.37} & \textbf{2.421} & \textbf{26.58} & \underline{32.85} & \textbf{78.43} & \textbf{86.64} & \textbf{78.33} & \textbf{2.383} \\
{\fontsize{8}{10}\selectfont QAT \textperiodcentered{} \ensuremath{\Delta} BF16} & {\fontsize{8}{10}\selectfont -0.11} & {\fontsize{8}{10}\selectfont -0.06} & {\fontsize{8}{10}\selectfont -0.05} & {\fontsize{8}{10}\selectfont -0.07} & {\fontsize{8}{10}\selectfont -0.11} & {\fontsize{8}{10}\selectfont +0.009} & {\fontsize{8}{10}\selectfont +1.56} & {\fontsize{8}{10}\selectfont +0.99} & {\fontsize{8}{10}\selectfont -0.39} & {\fontsize{8}{10}\selectfont -0.39} & {\fontsize{8}{10}\selectfont -0.90} & {\fontsize{8}{10}\selectfont +0.026} \\
\addlinespace[6pt]
VoxNexus-MT-0.6B SPT1 & 32.05 & 52.64 & 85.62 & \underline{90.61} & \underline{91.59} & \underline{2.583} & 25.03 & 32.04 & \underline{78.04} & \underline{85.40} & \underline{77.92} & \underline{2.518} \\
{\fontsize{8}{10}\selectfont QAT \textperiodcentered{} \ensuremath{\Delta} BF16} & {\fontsize{8}{10}\selectfont -1.41} & {\fontsize{8}{10}\selectfont -1.00} & {\fontsize{8}{10}\selectfont -0.67} & {\fontsize{8}{10}\selectfont -1.07} & {\fontsize{8}{10}\selectfont -0.89} & {\fontsize{8}{10}\selectfont +0.171} & {\fontsize{8}{10}\selectfont +0.02} & {\fontsize{8}{10}\selectfont +0.18} & {\fontsize{8}{10}\selectfont -0.79} & {\fontsize{8}{10}\selectfont -1.63} & {\fontsize{8}{10}\selectfont -1.31} & {\fontsize{8}{10}\selectfont +0.162} \\
\addlinespace[6pt]
Hy-MT2-1.8B 2bit & 32.26 & 52.49 & 83.94 & 87.67 & 88.99 & 2.909 & 22.61 & 31.13 & 75.90 & 81.22 & 75.45 & 2.889 \\
{\fontsize{8}{10}\selectfont QAT \textperiodcentered{} \ensuremath{\Delta} BF16} & {\fontsize{8}{10}\selectfont +0.23} & {\fontsize{8}{10}\selectfont +0.29} & {\fontsize{8}{10}\selectfont -1.10} & {\fontsize{8}{10}\selectfont -1.81} & {\fontsize{8}{10}\selectfont -1.64} & {\fontsize{8}{10}\selectfont +0.220} & {\fontsize{8}{10}\selectfont -0.62} & {\fontsize{8}{10}\selectfont -0.26} & {\fontsize{8}{10}\selectfont -1.47} & {\fontsize{8}{10}\selectfont -2.56} & {\fontsize{8}{10}\selectfont -2.09} & {\fontsize{8}{10}\selectfont +0.193} \\
\addlinespace[6pt]
Hy-MT2-1.8B 1.25bit & 29.82 & 50.99 & 83.73 & 88.42 & 89.53 & 2.849 & 22.20 & 30.78 & 76.22 & 82.78 & 76.77 & 2.748 \\
{\fontsize{8}{10}\selectfont QAT \textperiodcentered{} \ensuremath{\Delta} BF16} & {\fontsize{8}{10}\selectfont -2.22} & {\fontsize{8}{10}\selectfont -1.21} & {\fontsize{8}{10}\selectfont -1.31} & {\fontsize{8}{10}\selectfont -1.06} & {\fontsize{8}{10}\selectfont -1.10} & {\fontsize{8}{10}\selectfont +0.160} & {\fontsize{8}{10}\selectfont -1.03} & {\fontsize{8}{10}\selectfont -0.60} & {\fontsize{8}{10}\selectfont -1.16} & {\fontsize{8}{10}\selectfont -1.00} & {\fontsize{8}{10}\selectfont -0.77} & {\fontsize{8}{10}\selectfont +0.052} \\
\addlinespace[6pt]
Hy-MT3-1.8B Q4\_K\_M & 34.25 & 53.96 & 84.93 & 88.41 & 89.86 & 2.778 & 23.35 & 31.28 & 77.02 & 82.17 & 76.16 & 2.803 \\
{\fontsize{8}{10}\selectfont PTQ \textperiodcentered{} \ensuremath{\Delta} BF16} & {\fontsize{8}{10}\selectfont -0.57} & {\fontsize{8}{10}\selectfont -0.37} & {\fontsize{8}{10}\selectfont -0.33} & {\fontsize{8}{10}\selectfont -0.53} & {\fontsize{8}{10}\selectfont -0.42} & {\fontsize{8}{10}\selectfont +0.075} & {\fontsize{8}{10}\selectfont -0.45} & {\fontsize{8}{10}\selectfont -0.29} & {\fontsize{8}{10}\selectfont -0.28} & {\fontsize{8}{10}\selectfont -0.59} & {\fontsize{8}{10}\selectfont -0.39} & {\fontsize{8}{10}\selectfont +0.060} \\
\addlinespace[6pt]
Index-Translate-2B Q4\_K\_S & 30.92 & 50.72 & 81.17 & 81.07 & 82.29 & 3.725 & 21.46 & 30.41 & 72.15 & 75.80 & 70.76 & 3.471 \\
{\fontsize{8}{10}\selectfont PTQ \textperiodcentered{} \ensuremath{\Delta} BF16} & {\fontsize{8}{10}\selectfont -3.16} & {\fontsize{8}{10}\selectfont -2.77} & {\fontsize{8}{10}\selectfont -3.11} & {\fontsize{8}{10}\selectfont -5.85} & {\fontsize{8}{10}\selectfont -6.10} & {\fontsize{8}{10}\selectfont +0.687} & {\fontsize{8}{10}\selectfont -2.19} & {\fontsize{8}{10}\selectfont -1.40} & {\fontsize{8}{10}\selectfont -4.11} & {\fontsize{8}{10}\selectfont -5.36} & {\fontsize{8}{10}\selectfont -3.84} & {\fontsize{8}{10}\selectfont +0.504} \\
\addlinespace[6pt]
PLaMo-3-Translate-0.8B Q2\_K & 28.48 & 49.03 & 73.67 & 73.67 & 75.14 & 5.317 & 17.96 & 27.84 & 61.87 & 63.77 & 59.79 & 5.475 \\
{\fontsize{8}{10}\selectfont PTQ \textperiodcentered{} \ensuremath{\Delta} BF16} & {\fontsize{8}{10}\selectfont -6.89} & {\fontsize{8}{10}\selectfont -5.06} & {\fontsize{8}{10}\selectfont -9.96} & {\fontsize{8}{10}\selectfont -12.50} & {\fontsize{8}{10}\selectfont -12.32} & {\fontsize{8}{10}\selectfont +2.174} & {\fontsize{8}{10}\selectfont -5.40} & {\fontsize{8}{10}\selectfont -3.79} & {\fontsize{8}{10}\selectfont -11.99} & {\fontsize{8}{10}\selectfont -14.50} & {\fontsize{8}{10}\selectfont -12.67} & {\fontsize{8}{10}\selectfont +2.174} \\
\addlinespace[6pt]
PLaMo-3-Translate-0.8B Q4\_0 & 34.86 & 53.77 & 83.00 & 85.33 & 86.67 & 3.289 & 22.86 & 31.36 & 73.02 & 77.07 & 71.60 & 3.457 \\
{\fontsize{8}{10}\selectfont PTQ \textperiodcentered{} \ensuremath{\Delta} BF16} & {\fontsize{8}{10}\selectfont -0.52} & {\fontsize{8}{10}\selectfont -0.33} & {\fontsize{8}{10}\selectfont -0.63} & {\fontsize{8}{10}\selectfont -0.84} & {\fontsize{8}{10}\selectfont -0.79} & {\fontsize{8}{10}\selectfont +0.146} & {\fontsize{8}{10}\selectfont -0.51} & {\fontsize{8}{10}\selectfont -0.27} & {\fontsize{8}{10}\selectfont -0.84} & {\fontsize{8}{10}\selectfont -1.20} & {\fontsize{8}{10}\selectfont -0.87} & {\fontsize{8}{10}\selectfont +0.155} \\
\addlinespace[6pt]
PLaMo-3-Translate-2B Q2\_K & \underline{35.88} & \underline{54.57} & 84.46 & 87.53 & 88.76 & 2.989 & 24.13 & 32.39 & 75.58 & 80.47 & 74.20 & 3.109 \\
{\fontsize{8}{10}\selectfont PTQ \textperiodcentered{} \ensuremath{\Delta} BF16} & {\fontsize{8}{10}\selectfont -1.68} & {\fontsize{8}{10}\selectfont -1.16} & {\fontsize{8}{10}\selectfont -1.63} & {\fontsize{8}{10}\selectfont -2.32} & {\fontsize{8}{10}\selectfont -1.98} & {\fontsize{8}{10}\selectfont +0.391} & {\fontsize{8}{10}\selectfont -1.72} & {\fontsize{8}{10}\selectfont -1.03} & {\fontsize{8}{10}\selectfont -2.02} & {\fontsize{8}{10}\selectfont -3.21} & {\fontsize{8}{10}\selectfont -2.24} & {\fontsize{8}{10}\selectfont +0.420} \\
\addlinespace[6pt]
PLaMo-3-Translate-2B Q4\_0 & \textbf{37.30} & \textbf{55.54} & \underline{85.93} & 89.60 & 90.55 & 2.643 & \underline{25.62} & \textbf{33.25} & 77.42 & 83.31 & 76.35 & 2.745 \\
{\fontsize{8}{10}\selectfont PTQ \textperiodcentered{} \ensuremath{\Delta} BF16} & {\fontsize{8}{10}\selectfont -0.26} & {\fontsize{8}{10}\selectfont -0.19} & {\fontsize{8}{10}\selectfont -0.16} & {\fontsize{8}{10}\selectfont -0.25} & {\fontsize{8}{10}\selectfont -0.19} & {\fontsize{8}{10}\selectfont +0.045} & {\fontsize{8}{10}\selectfont -0.23} & {\fontsize{8}{10}\selectfont -0.17} & {\fontsize{8}{10}\selectfont -0.17} & {\fontsize{8}{10}\selectfont -0.37} & {\fontsize{8}{10}\selectfont -0.10} & {\fontsize{8}{10}\selectfont +0.056} \\
\bottomrule\end{tabular}\end{table}

\end{document}